\documentclass[lettersize,journal]{IEEEtran}
\usepackage{amsmath,amsfonts}
\usepackage{algorithm}
\usepackage{algpseudocode}
\usepackage{array}
\usepackage[caption=false,font=normalsize,labelfont=sf,textfont=sf]{subfig}
\usepackage{textcomp}
\usepackage{stfloats}
\usepackage{url}
\usepackage{verbatim}
\usepackage{graphicx}
\usepackage{cite}
\usepackage{hyperref}

\newcolumntype{P}[1]{>{\raggedright\let\newline\\\arraybackslash\hspace{0pt}}m{#1}}
\usepackage{booktabs} 
\usepackage{longtable}   
\usepackage{amssymb}

\usepackage{multirow}

\usepackage{mathtools}
\usepackage{siunitx}

\usepackage{microtype}
\usepackage{placeins}
\begin{document}

\title{Mapless Asynchronous Coordination of Heterogeneous Robot Teams via Multi-Agent Reinforcement Learning}

\author{Milad~Farjadnasab and~Shahin~Sirouspour%
\thanks{M. Farjadnasab and S. Sirouspour are with the Department of Electrical and Computer Engineering, McMaster University, Hamilton, ON L8S 4L8, Canada (e-mail: mfarjadnasab@gmail.com; sirous@mcmaster.ca).}%
\thanks{The code is available at \url{https://github.com/mylad13/MACMAT}.}}

\maketitle

\begin{abstract}
Deploying heterogeneous multi-agent systems in dynamic, unknown environments poses significant coordination challenges, particularly when global state information is unavailable and communication is intermittent. Traditional map-based and synchronous coordination methods are inherently fragile in these settings, often failing when moving obstacles corrupt occupancy grids or when variable task execution times disrupt step-by-step planning. To bridge this gap, we introduce the Memory-augmented Asynchronous Class-based Multi-Agent Transformer (MACMAT) framework, a decentralized architecture for mapless, target-driven navigation of heterogeneous robotic teams through multi-agent reinforcement learning (MARL). To balance sample efficiency with specialized behavior, MACMAT employs a hybrid parameter-sharing paradigm, utilizing a shared neural network backbone for state estimation alongside class-specific action heads for truly heterogeneous decision-making. Agents achieve asynchronous coordination by learning to select high-level temporally-extended macro-actions---egocentric navigational waypoints---that advance the team objective. Within this framework, we investigate two primary MARL strategies: Decentralized training, where agents act as independent learners optimizing strict local policies, and Centralized training, which utilizes a transformer-based graph attention network to integrate peer state estimates. Furthermore, we evaluate the efficacy of different memory architectures---Continuous-Time, Discrete-Time, and Mixed-Memory Recurrent Neural Networks (RNNs)---in handling the variable temporal gaps inherent in asynchronous execution. We evaluate these approaches in simulated search and rescue missions featuring severe communication loss, localization failures, and dynamic obstacles. The results show our proposed framework's high task reliability, temporal efficiency, and zero-shot adaptability to novel environment scales and team compositions.
\end{abstract}

\begin{IEEEkeywords}
Multi-Agent Reinforcement Learning, Multi-Robot Systems, Heterogeneous Systems, Search and Rescue
\end{IEEEkeywords}

\section{Introduction} \label{introduction}
\IEEEPARstart{M}{ulti}-agent systems are increasingly deployed in complex, dynamic scenarios such as search and rescue (SAR) \cite{queralta2020collaborative}, large-scale environmental monitoring \cite{dunbabin2012robots}, and automated industrial inspection \cite{correll2009multirobot}. Effective mission planning in these domains demands flexible coordination among heterogeneous teams, whose complementary capabilities enable them to tackle a broader range of tasks than homogeneous teams.

\begin{figure}
    \centering
    \includegraphics[width=0.45\textwidth]{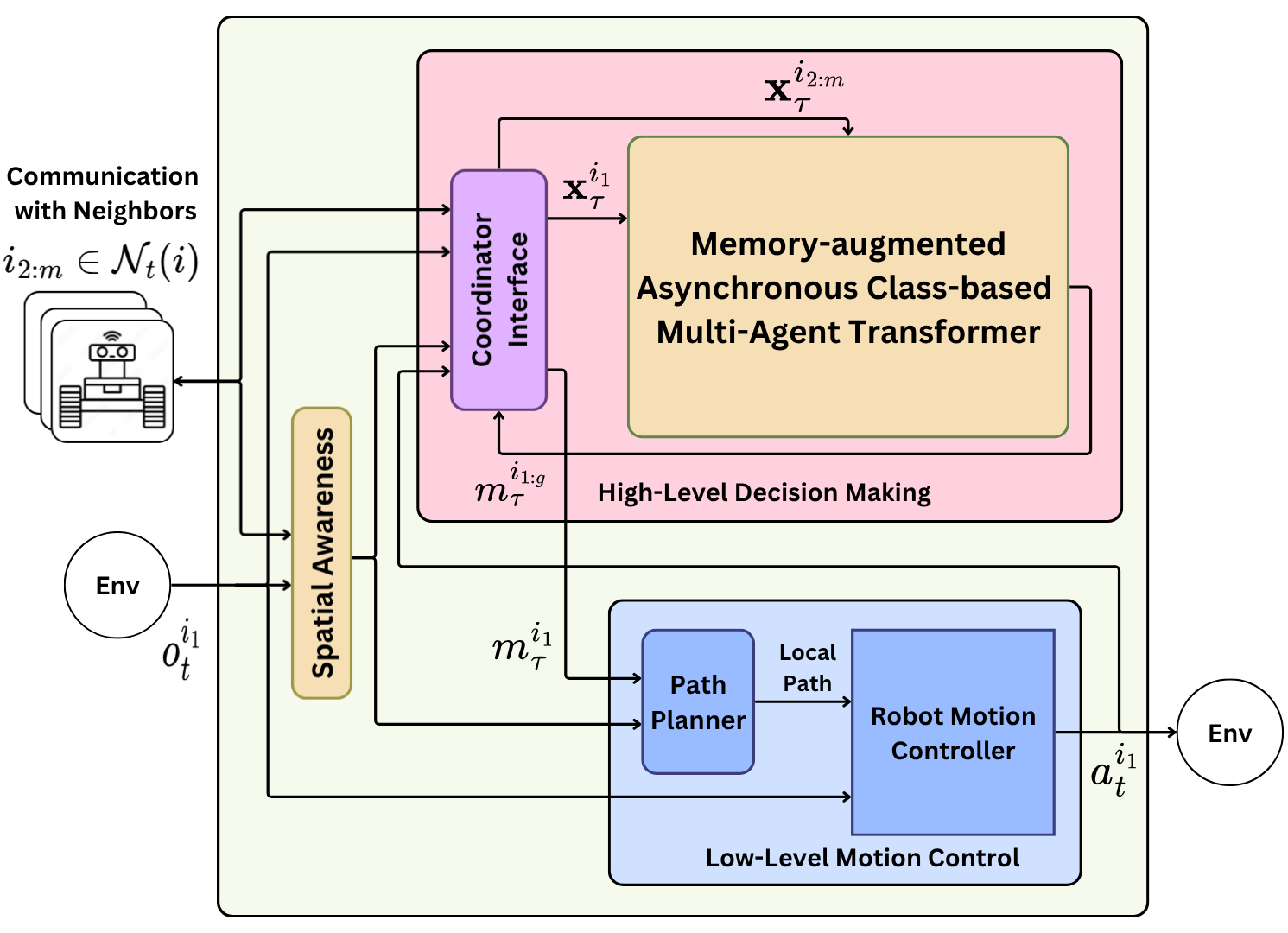}
    \caption{A high-level view of the proposed framework for distributed cooperative mission planning deployed on a \textit{coordinator} agent. The architecture consists of three core onboard modules for sensing, planning, and acting, while allowing communication with neighbors to efficiently share mission-related information.}
    \label{fig:CATMiP}
\end{figure}

A significant challenge in multi-agent coordination arises in unknown, dynamic environments where consistent communication is not guaranteed. While physical robotic deployments often rely heavily on Simultaneous Localization and Mapping (SLAM) or global maps, these heuristics frequently fail or become computationally prohibitive when environments change rapidly. We abstract these physical constraints into a decentralized, mapless, target-driven navigation formulation, building upon the Cooperative and Asynchronous Transformer-based Mission Planning (CATMiP) framework \cite{catmip}, summarized in Figure \ref{fig:CATMiP}. 
The \emph{Memory-augmented Asynchronous Class-based Multi-Agent Transformer (MACMAT)} extends this paradigm by substituting global maps with fully decentralized, memory-based coordination, ensuring robust performance in environments where traditional map-based algorithms fail. To effectively manage the behavioral and physical heterogeneity of the team, MACMAT employs a hybrid parameter-sharing paradigm. By utilizing a shared neural network backbone to learn robust spatial representations alongside independent, class-specific decision heads, the framework maximizes sample efficiency during training while facilitating highly specialized behaviors during execution.

Furthermore, shifting control from synchronous primitive actions to asynchronous, high-level macro-actions introduces a critical temporal challenge: executing a macro-action takes a variable amount of time depending on terrain, distance, and the presence of obstacles. Because standard discrete-time recurrent models inherently assume uniform step intervals, we investigate the integration of continuous-time and mixed-memory recurrent neural networks (RNNs) within the MACMAT framework. By explicitly modeling the irregular temporal gaps between decisions, these architectures aim to improve the agents' ability to maintain accurate state beliefs over asynchronous horizons.

To facilitate teamwork without a global map or permanent centralized controller, agents form dynamic communication neighborhoods. A locally elected coordinator aggregates state representations from connected peers and sequentially generates class-specific macro-actions for active agents, i.e., those currently requiring new assignments. Such dynamic and local grouping ensures scalability to large team sizes and helps mitigate miscoordination.

To validate our approach, we conduct extensive evaluations in a custom Minigrid-based simulator, MiniSAR. Our experiments systematically test the framework's ability to locate dynamic targets in unseen, highly dynamic environments, including scenarios with moving obstacles that inherently break traditional map-based navigation pipelines. Furthermore, we demonstrate the learned policy's potential for zero-shot combinatorial generalization across varying environment dimensions, team scales, and heterogeneous compositions.

The primary contributions of this work can be summarized as:
\begin{itemize}
    \item We propose the MACMAT framework, a decentralized, mapless, and asynchronous architecture for heterogeneous multi-agent coordination. To balance sample efficiency with specialized behavior, we introduce a hybrid parameter-sharing paradigm that pairs a shared state-estimation backbone with class-specific decision heads.
    \item We compare two MARL coordination strategies within this framework---independent decentralized training (MACMAT-IL) versus centralized transformer-based graph attention (MACMAT-CT)---and propose the integration of continuous-time liquid memory networks to process the irregular temporal gaps of asynchronous execution.
    \item We conduct extensive SAR experiments under severe communication loss, localization failures, and dynamic obstacles. Our evaluations demonstrate the framework's high task reliability, temporal efficiency, and zero-shot combinatorial generalization to novel environment scales and team compositions.
\end{itemize}

\section{Background and Related Works} \label{related_works}

\subsection{Multi-Robot Mapless Navigation and Macro-Actions}
Cooperative multi-agent decision-making is traditionally modeled as a Decentralized Partially Observable Markov Decision Process (Dec-POMDP) \cite{bernstein2002dec-pomdp}. However, real-world robotic tasks are temporally extended, making synchronous, step-by-step coordination highly inefficient. The Macro-Action Dec-POMDP (MacDec-POMDP) framework \cite{Amato2019} and its heterogeneous extension, the Class-based MacDec-POMDP (CMacDec-POMDP) \cite{catmip}, resolve this bottleneck by enabling asynchronous decision-making over high-level skills.

Executing these macro-actions in dynamic environments poses significant challenges for traditional map-based navigation. In such scenarios, moving objects degrade Simultaneous Localization and Mapping (SLAM) performance and corrupt global occupancy grids \cite{bahraini2018slam}. Consequently, mapless target-driven navigation has emerged as a robust alternative \cite{devo2020towards, kulhanek2021visual, mezghan2022memory}. While recent methods like NavFormer \cite{wang2024navformer} successfully apply transformers to this domain and hierarchical reinforcement learning has been utilized to address local minima and target tracking \cite{gao2024mapless, li2023predictive}, these approaches largely focus on single-agent operations. Extending truly collaborative, mapless target-driven navigation to multi-robot teams operating under limited communication remains an open challenge.

\subsection{Asynchronous Memory and Continuous-Time Networks}
Shifting from synchronous primitive actions to asynchronous macro-actions introduces a critical challenge: processing the irregular temporal gaps between decision steps. Discrete-Time Recurrent Neural Networks (DT-RNNs), such as LSTMs, have been widely applied to provide temporal memory and enable agents to infer a belief of state variables in partially-observable environments \cite{lambrechts2022recurrent, wierstra2007memory_pomdp}. However, DT-RNNs inherently assume evenly spaced decision intervals and do not explicitly account for the asynchronous nature of MacDec-POMDPs.  

Conversely, Continuous-Time Neural Networks (CTNNs) explicitly model system dynamics as a continuous function of time governed by Ordinary Differential Equations (ODEs), inherently suiting them for irregularly sampled data \cite{chen2018neural}. In particular, Liquid Time-Constant (LTC) networks formulate the ODE's time constant as a learnable function of the current input and hidden state, empowering agents to extrapolate and make inferences even in unfamiliar scenarios \cite{chahine2023robust}. When structured as Neural Circuit Policies (NCPs), these continuous models leverage a sparse, bio-inspired wiring diagram that drastically reduces the parameter count and acts as a low-pass filter, which has been shown to provide exceptional robustness to environmental noise \cite{lechner2020neural}. 

Recently, Hasani et al. provided a tightly bounded approximation of these continuous dynamics, presenting the Closed-form Continuous-time (CfC) architecture, which circumvents the need for computationally expensive numerical ODE solvers while matching or exceeding the performance of traditional RNNs \cite{hasani2022closed}. By integrating these sparse, continuous-time modules into mixed-memory architectures, we aim to investigate whether agents can more robustly process the variable time gaps of asynchronous execution while relying on traditional discrete components to retain the gradient flow necessary for long-horizon learning \cite{hasani2022closed, vorbach2021causal}.

\subsection{Heterogeneous Multi-Agent Coordination}
Properly addressing multi-robot coordination requires understanding the nature of the team's diversity. Following the taxonomy proposed by Bettini et al. \cite{bettini2023hetgppo}, multi-robot systems can exhibit physical heterogeneity (varying hardware or mobility constraints) and behavioral heterogeneity (optimizing shared or distinct sub-objectives). A critical requirement for deploying these teams in the real world is \emph{Combinatorial Generalization} \cite{mahajan2022generalization}. Standard MARL models are typically trained for a fixed team size and composition, often failing when agents are substituted or communication networks fragment.

To coordinate these diverse agents, existing methods generally rely on learning independent policies, using a shared policy, or adopting a hybrid approach. Independent learning models maximize expressiveness for diverse capabilities but suffer from sample inefficiency, credit assignment issues, and miscoordination, frequently leading to training instability. The Heterogeneous-Agent Reinforcement Learning (HARL) framework mitigates this via a sequential update scheme based on the \textit{multi-agent advantage decomposition theorem} \cite{kuba2021trust, zhong2024heterogeneous}. Alternatively, parameter sharing vastly improves sample efficiency, though it can limit specialized behaviors. In this vein, the Multi-Agent Transformer (MAT) leverages a shared encoder-decoder architecture to autoregressively generate actions, excelling in heterogeneous tasks \cite{wen2022multiagent}. Building on this sequential foundation, the Asynchronous Multi-Agent Transformer (AMAT) extends advantage decomposition to temporally extended actions for robotic teams \cite{catmip}. To balance shared learning with specialized behavior, recent hybrid models like the Role-based Multi-Agent Transformer (RoMAT) \cite{Wang2024RoMAT} and Capability-Oriented Multi-Agent Transformer (COMAT) \cite{cai2024transformer} partition parameters by agent roles. However, these architectures fundamentally assume synchronous control and rely on centralized observations. Consequently, they are ill-suited for the realities of physical robotic deployments, where temporally extended actions lead to inherently asynchronous execution and unreliable communication renders centralized control strategies infeasible.

This paper bridges the existing gap by introducing a decentralized, asynchronous, and mapless transformer-based framework capable of coordinating heterogeneous teams under intermittent communication. By leveraging a sequential, transformer-based architecture coupled with class-specific decision heads, MACMAT dynamically grounds teammate capabilities and adapts to unseen team scales and configurations without requiring costly retraining. Furthermore, by incorporating the aforementioned LTC networks into select variants, we investigate how the input-dependent dynamics of liquid neurons---which remain flexible during inference---might facilitate test-time adaptation, allowing agents to adjust their reaction speeds to match the complexity of incoming data streams \cite{wahidi2025scale}.

\section{Preliminaries and Problem Statement} \label{preliminaries}

\subsection{The CMacDec-POMDP and Sequential Decision-Making}
To formalize the challenge of coordinating a diverse team under partial observability and asynchronous execution, we formulate the problem as a Class-based Macro-Action Decentralized Partially Observable Markov Decision Process (CMacDec-POMDP) \cite{catmip}. Let the team consist of $N$ agents divided into $C \leq N$ distinct classes based on their physical and behavioral capabilities. The framework is described by the tuple $\langle \mathcal{I}, \mathcal{C}, S, \{M^{c}\}, \{A^{c}\}, P, \{R^{c}\}, \{\zeta^{c}\}, \{Z^{c}\}, \{\Omega^{c}\}, \{O^{c}\}, \gamma, h \rangle$, where:
\begin{itemize}
    \item $\mathcal{I} = \{1, \ldots, N\}$ is the finite set of agents;
    \item $\mathcal{C} = \{1, \ldots, C\}$ is the set of agent classes, with $C(i)$ denoting the specific class of agent $i$;
    \item $S$ is the global state space;
    \item $M^{c}$ and $A^{c}$ are the macro-action and primitive action spaces for class $c$. The joint spaces across the team are $M = \times_i M^{C(i)}$ and $A = \times_i A^{C(i)}$;
    \item $P: S \times A \times S \to [0,1]$ is the state transition probability function;
    \item $R^{c}: S \times A \to \mathbb{R}$ is the class-specific reward function, allowing for the optimization of distinct sub-objectives;
    \item $\zeta^{c}$ and $\Omega^{c}$ are the macro-observation and primitive observation spaces for class $c$;
    \item $Z^{c}: \zeta^{c} \times M^{c} \times S \to [0,1]$ and $O^{c}: \Omega^{c} \times A^{c} \times S \to [0,1]$ are the emission functions for macro and primitive observations, respectively;
    \item $\gamma \in [0,1]$ is the discount factor, and $h$ is the maximum episode horizon.
\end{itemize}

Because macro-actions are temporally extended, decision-making is naturally asynchronous. Let $t = 0, 1, \ldots, h$ denote the synchronized primitive time steps of the environment, and $\tau = 0, 1, \ldots, T$ represent the asynchronous global macro-steps triggered whenever any agent requires a new command. At each $t$, the team is dynamically partitioned into an \emph{active} set ($\mathcal{A}_t$) requiring new macro-actions, and a \emph{busy} set ($\mathcal{B}_t = \mathcal{I} \setminus \mathcal{A}_t$) actively executing previously assigned ones.  The mapping $\psi: \{0, \ldots, T\} \to \{0, \ldots, h\}$ maps macro-step $\tau$ to the corresponding primitive time step $t_\tau$. Each agent $i$ maintains a local macro-step index $\tau^i$ and a mapping $\kappa^i(\tau^i)$ that relates local to global macro-steps.

A macro-action for agent $i$ is defined as $m^i = \langle \beta_{m^i}, \mathcal{I}_{m^i}, \pi_{m^i}\rangle$, comprising a termination condition $\beta_{m^i}$, an initiation set $\mathcal{I}_{m^i}$, and a low-level local controller $\pi_{m^i}$. This hierarchical structure abstracts away low-level motor control, allowing the high-level policy to focus entirely on spatial coordination. While the full transition model $P$ is unknown to the agents, simulation enables sampling-based learning of macro-action effects and rewards \cite{Amato2019}.

This formulation accommodates mixed cooperative missions where each agent $i$ seeks to maximize its expected discounted return:
\begin{equation}
    v^i(\bar{\mu}) = \mathbb{E}_{\bar{\mu},\bar{\pi}}\left[\sum_{t=0}^{h-1}\gamma^t r^i_t \;\middle|\; s_0\right],
\end{equation}
where $r^i_t = R^{C(i)}(s_t, \bar{a}_t)$, $\bar{\pi} = (\pi^1, \ldots, \pi^N)$ is the joint low-level policy, and $\bar{\mu} = (\mu^1, \ldots, \mu^N)$ is the joint high-level macro-policy.

To efficiently optimize $\bar{\mu}$ and overcome the credit assignment problem inherent in heterogeneous teams, we leverage the multi-agent advantage decomposition theorem \cite{kuba2021trust}. During any macro-step $\tau$, agents in the active set $\mathcal{A}_t$ select their actions sequentially rather than simultaneously. Each agent conditions its decision on both its local history and the actions already chosen by preceding agents in the sequence. This autoregressive structure reduces the complexity of joint policy optimization from exponential to linear with respect to the number of agents, guaranteeing monotonic performance improvement during training and laying the mathematical groundwork for the transformer-based architecture proposed in Section \ref{sec:macmat_framework}.

\subsection{Problem Statement and Operational Assumptions} \label{sec:problem_statement}
We evaluate our framework within a cooperative SAR mission emphasizing exploration and mapless target-driven navigation. The team features two classes of behavioral and physical heterogeneity: \emph{Scouts} (fast, lightweight robots specialized for rapid exploration) and \emph{Rescuers} (slower, heavy-duty robots capable of physically interacting with targets). The team must locate and intercept dynamic targets without constructing a global map, operating under the following real-world assumptions, some of which are abstracted away in our gridworld simulations:

\paragraph{Mapless Localization}
Each robot \(i\) localizes itself relative to a shared, fixed deployment frame \(\mathcal{F}\) using an onboard visual--inertial odometry (VIO) stack without relying on loop-closure or global pose-graph optimization \cite{ORBSLAM3_TRO}. While the frame is shared, agents do not share a spatial map of obstacles; only their relative coordinates within that frame. We model VIO drift as a first-order Gaussian random-walk. Let \(\mathbf{P}^i_t=[x^i_t, y^i_t, \theta^i_t]^T\) denote the true 2D pose of the robot at time $t$. Letting \(d_t\) be the cumulative path length traveled, and \(k_p\) and \( k_\theta \) represent the position and orientation drift rates respectively, the noisy self-pose estimate at time step \(t\) is \(\hat{\mathbf{P}}^i_t=[\hat{x}^i_t, \hat{y}^i_t, \hat{\theta}^i_t]^T\) and given by:
\begin{equation}
\hat{\mathbf{P}}^i_t = \mathbf{P}^i_t + \mathbf{n}_t, \quad \mathbf{n}_t \sim \mathcal{N}\!\Bigl(\mathbf{0}, \operatorname{diag}\bigl(k_p^2 d_t,\;k_p^2 d_t,\;k_\theta^2 d_t\bigr)\Bigr).
\end{equation}

\paragraph{Semantic Grid Formation and Target Recognition}
Rather than a global map, agents construct a transient, egocentric \(L \times L\) semantic grid. Each cell is classified via onboard object detection and segmentation \cite{feng2020semantic, jiao2024realsemantic} as empty, unknown, or containing entities of interest. Agents are initialized with the visual signatures of \( N_{targets} \) targets but not their coordinates. Upon detecting a target, the agent logs its relative position and broadcasts this state to connected peers.

\paragraph{Low-Level Motion Control}
The high-level policy $\bar{\mu}$ outputs a macro-action in the form of a local waypoint. All robots are equipped with a high-frequency (\qtyrange{10}{20}{\hertz}) local planner (e.g., Model Predictive Path Integral) operating on a continuously updated local costmap \cite{elbouhy2025comparative}. This planner handles immediate dynamic obstacle avoidance while generating the low-level velocity commands required to reach the waypoint.

\begin{figure}
    \centering
    \includegraphics[width=0.45\textwidth]{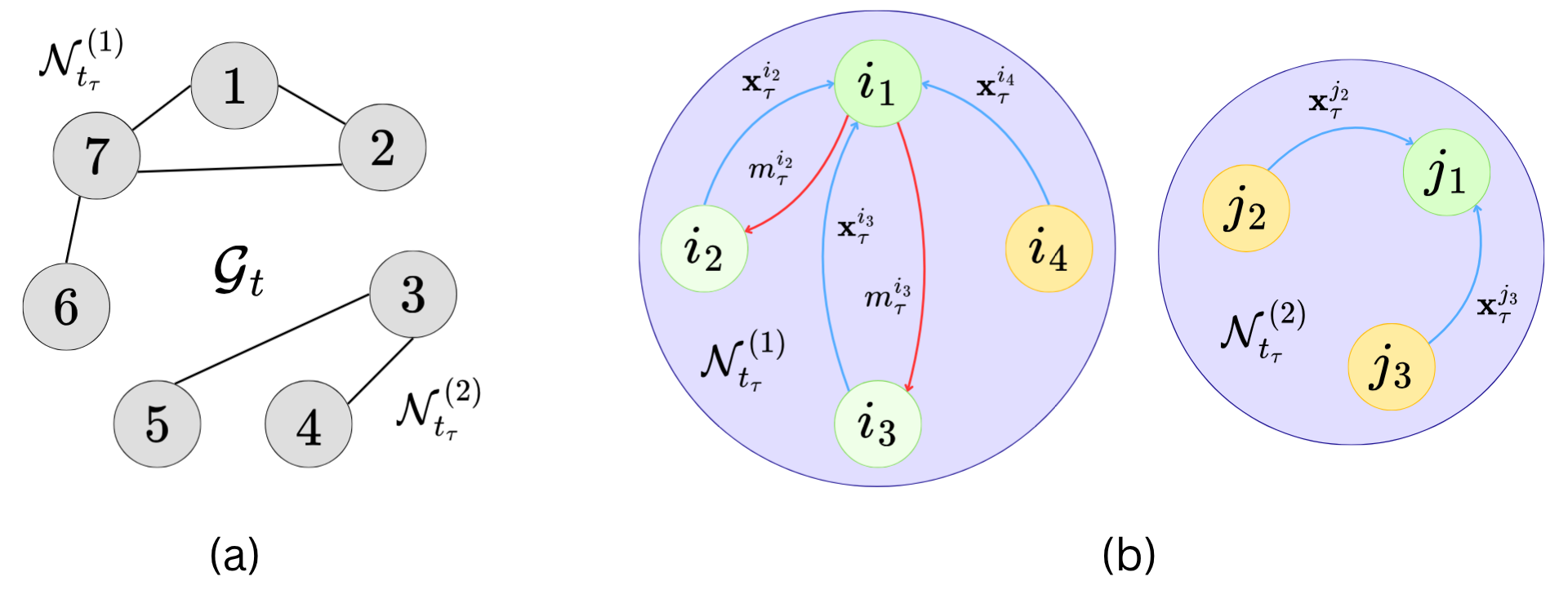}
    \caption{Distributed execution scenario with 7 agents. (a) The network graph at time \(t_{\tau}\) splits into two communication neighborhoods: \(\mathcal{N}^{(1)}_{t_\tau}=\{1,2,6,7\}\) and \(\mathcal{N}^{(2)}_{t_\tau}=\{3,4,5\}\). (b) Information exchange during decision-making: Coordinator agents \(i_1\) and \(j_1\) receive state representations from all agents in their neighborhood and transmit macro-actions back to the active subset. In this example, \(\mathcal{N}_{t_{\tau}}^{(1)}\) contains three active agents, while \(\mathcal{N}_{t_{\tau}}^{(2)}\) contains one.}
    \label{fig:distributed_comm}
\end{figure}

\paragraph{Distributed Control in Communication Neighborhoods}
To maintain coordination without centralized infrastructure, the robots form a Mobile Ad Hoc Network (MANET) \cite{MANETs2021Ramphull}. Recent works in multi-agent cooperative search frequently model intermittent communication as a globally synchronized, periodic cycle of connected and disconnected intervals \cite{fu2025multi}. While useful as a theoretical baseline, this assumption fails to capture the spatial realities of robotic deployment in complex, dynamic environments. Instead, our framework dynamically fractures the team into disconnected communication neighborhoods \(\mathcal{N}_{t}^{(k)}\) based on distance and signal decay. At any time \(t\), the network topology is a dynamic graph \(\mathcal{G}_t=(\mathcal{I},\mathcal{E}_t)\). Edges \((i,j)\) form probabilistically based on the Euclidean distance \(d_{ij,t}\) between agents, up to a maximum range \(d_{\text{max}}\):
\begin{equation} \label{comm_probability}
\Pr\bigl((i,j)\bigr) =
\begin{cases}
\exp\left(-\dfrac{d_{ij,t}^2}{\sigma_{com}^2}\right), & \text{if } d_{ij,t} \le d_{\text{max}} \\
0, & \text{otherwise}
\end{cases}
\end{equation}
As agents explore, the team naturally splits into these ad hoc neighborhoods. Agents within a shared neighborhood dynamically elect an active \emph{coordinator} to serve as the local inference node. This coordinator aggregates spatial and mission data from its peers, executes the sequential decision-making process for the subset of agents currently requiring new macro-actions, and dispatches the results. Figure \ref{fig:distributed_comm} illustrates an example of this dynamic network topology.

\section{The MACMAT Framework} \label{sec:macmat_framework}
The Memory-augmented Asynchronous Class-based Multi-Agent Transformer (MACMAT) is designed for the asynchronous, mapless operation of heterogeneous teams. While the policy network is trained in a centralized manner, the framework operates as a distributed system during deployment. It maps multi-modal macro-observations to macro-actions through three integrated modules, processing data locally on elected coordinator nodes as local communication graphs evolve throughout the mission.

\subsection{Input Representations (Macro-Observations)}
\begin{figure}[htbp]
    \centering
    \includegraphics[width=0.4\textwidth]{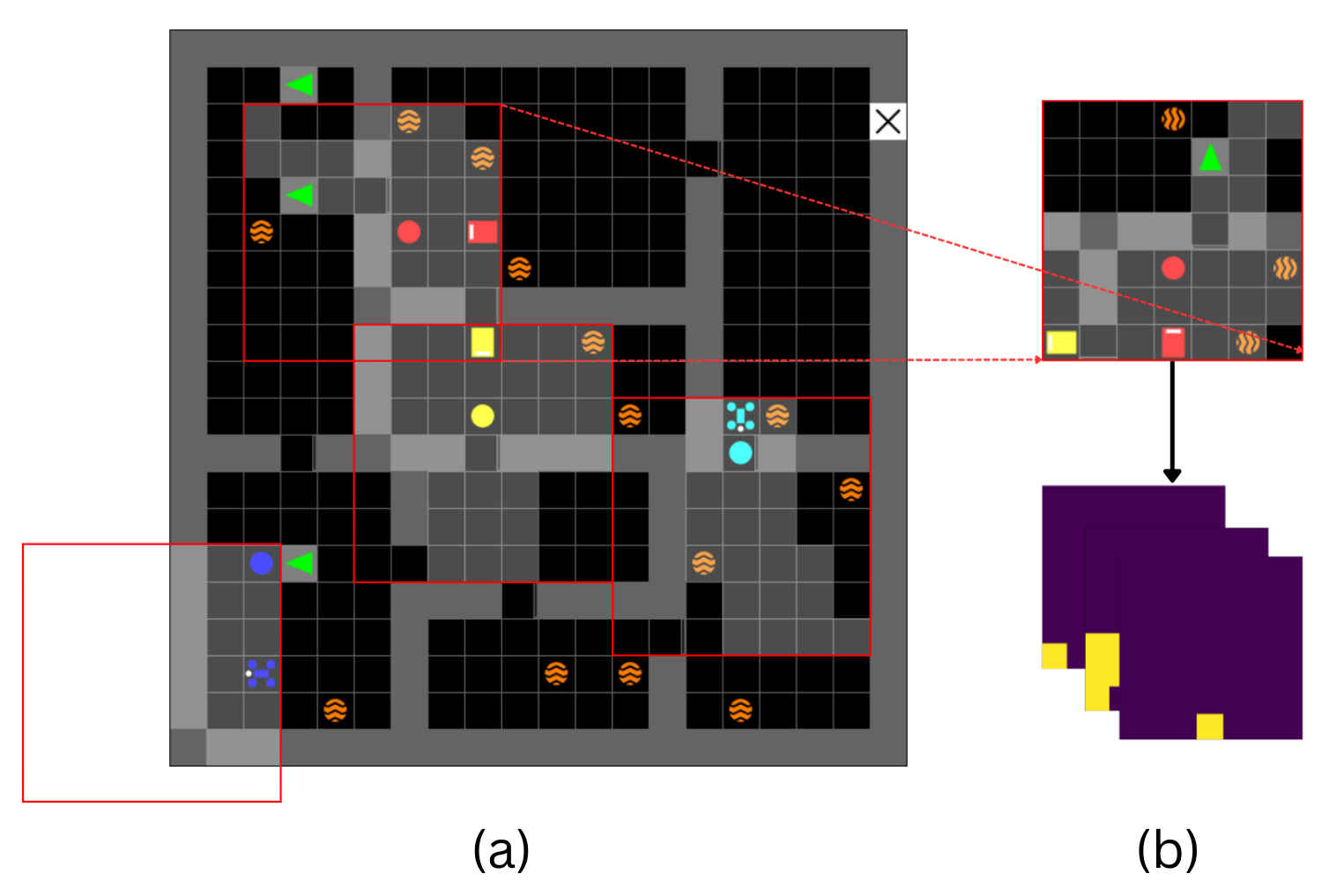}
    \caption{(a) The local view of each agent is marked by red squares. (b) A Rescuer agent's local view is parsed into multiple channels encoding different information.}
    \label{fig:local_grid}
\end{figure}

At each decision-step $\tau$, an active agent $i$ processes its raw sensor data into a compact macro-observation $z^{i}_\tau = (G^{i}_\tau, \tilde{P}^{i}_\tau, T^{i}_\tau, C^{i})$, which consists of:

\begin{itemize}
    \item \textbf{Local Semantic Grid ($G^{i}_\tau$):} A $7 \times L \times L$ egocentric, top-down representation of the agent's immediate surroundings (Figure \ref{fig:local_grid}). The seven channels encode: (1) a visibility mask, (2) static and dynamic obstacles, (3) doorways, (4) targets, (5) Rescuer agents (including the ego-agent if a Rescuer), (6) Scout agents (including the ego-agent if a Scout), and (7) the projected relative waypoint of the agent's previous macro-action. This tensor is processed via a 2D Convolutional Neural Network (CNN).
    \item \textbf{Normalized Pose ($\tilde{P}^{i}_\tau$):} The agent's VIO-estimated pose, normalized to the environment bounds $S$. It is represented as the vector $[\hat{x}^{i}_\tau/S, \hat{y}^{i}_\tau/S, \cos\hat{\theta}^{i}_\tau, \sin\hat{\theta}^{i}_\tau]^\top$ and processed through a feed forward layer.
    \item \textbf{Target Set ($T^{i}_\tau$):} A permutation-invariant set containing the normalized relative positions and one-hot interaction statuses (known, rescued, lost) of detected targets. These sets are encoded into compact latent vectors using Set Transformers \cite{lee2019set}.
    \item \textbf{Agent Class Identifier ($C^{i}$):} A one-hot vector indicating the agent's physical class. Note that this component is exclusively utilized during the \textit{NoClass} ablation study (Section \ref{sec:experiments}) to allow shared upstream parameters to condition on the robot's capabilities when class-specific action heads are removed.
\end{itemize}

\begin{figure}[htbp]
    \centering
    \includegraphics[width=0.4\textwidth]{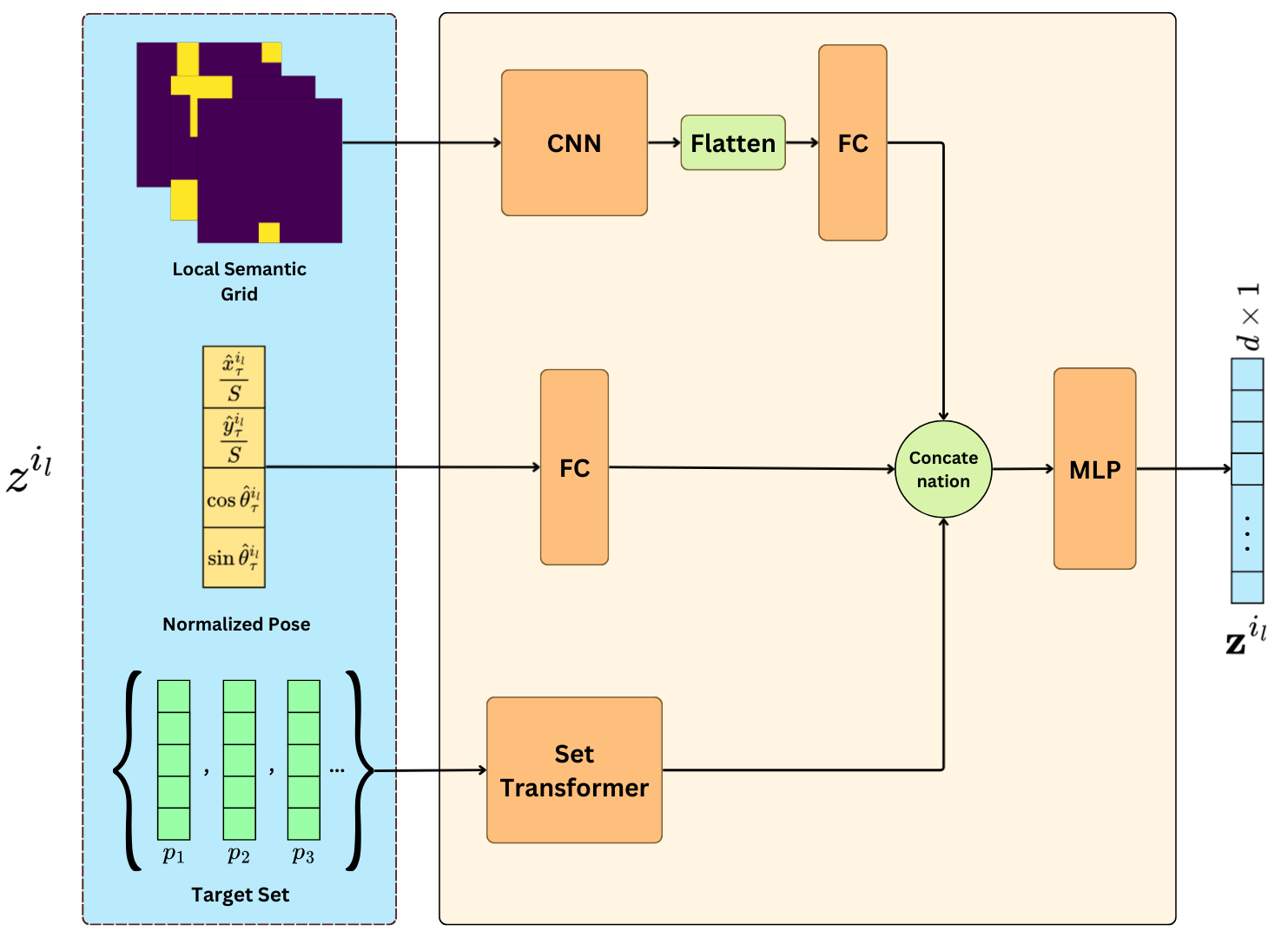}
    \caption{The Macro-Observation Embedder converts a multi-modal macro-observation \(z^{i_l}\)---containing agent \(i_l\)'s local semantic grid, its normalized pose, and its set of known targets---into an embedding vector \(\mathbf{z}^{i_l}\in \mathbb{R}^d\). }
    \label{fig:mo_embedder}
\end{figure}

These modalities are concatenated and embedded into a single observation vector $\mathbf{z}^{i}_\tau$, as shown in Figure \ref{fig:mo_embedder}.

\subsection{Policy Architecture and Distributed Execution}
After generating the macro-observation embedding $\mathbf{z}^{i}_\tau$, it is processed by the MACMAT policy network onboard each robot.

\subsubsection{Agent State Encoder and Memory Architectures} \label{sec:memory}
Because macro-actions (e.g., navigating to a relative waypoint) take varying amounts of time to complete depending on terrain and distance, decision intervals in the CMacDec-POMDP are inherently irregular. The RNN module within the Agent State Encoder captures the agent's history and processes these temporal gaps. 

\begin{figure}[htbp]
    \centering
    \includegraphics[width=0.45\textwidth]{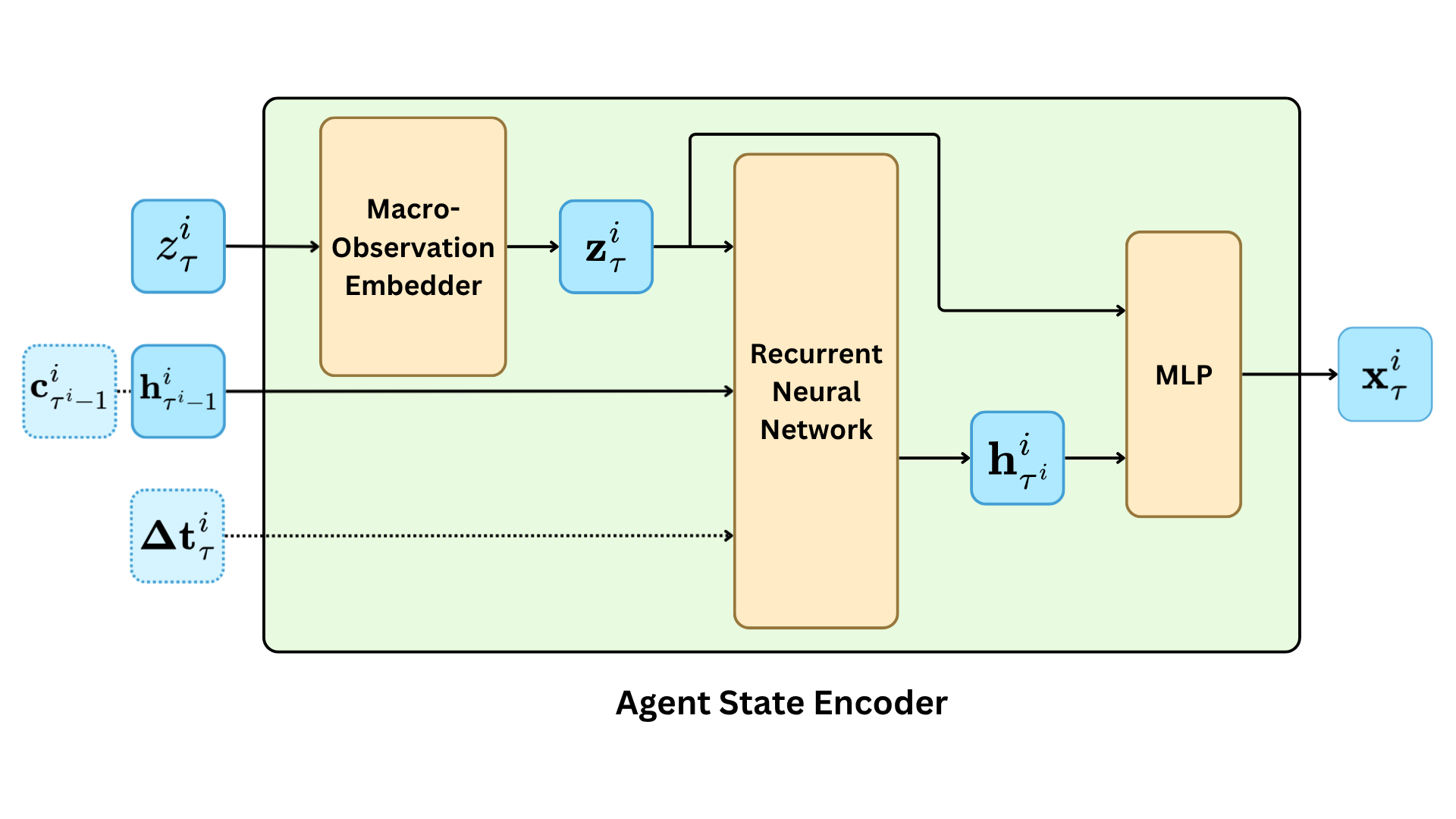}
    \caption{Architecture of the Agent State Encoder. The module processes the raw macro-observation \(z^i_\tau\) into a fixed-size embedding \(\mathbf{z}^i_\tau\). This embedding is passed to the RNN module alongside the previous memory state \(\mathbf{h}^i_{\tau-1}\) and the time since its last decision \(\Delta t^i_\tau\) to compute the updated hidden state \(\mathbf{h}^i_{\tau}\). Finally, the current embedding and updated memory are concatenated and fused via an MLP to produce the Agent State Representation \(\mathbf{x}^i_\tau\).}
    \label{fig:Agent_State_Encoder}
\end{figure}

The RNN takes the macro-observation embedding $\mathbf{z}^{i}_\tau$, the previous memory state $\mathbf{h}^{i}_{\tau-1}$, and the elapsed continuous time $\Delta t^{i}_\tau$ to compute an updated memory state $\mathbf{h}^{i}_\tau$. This memory is then concatenated with the current observation embedding and fused via a Multi-Layer Perceptron (MLP) to produce the compact \textit{Agent State Representation}, $\mathbf{x}^{i}_\tau$ (Figure \ref{fig:Agent_State_Encoder}).

\begin{figure}[htbp]
    \centering
    \includegraphics[width=0.5\textwidth]{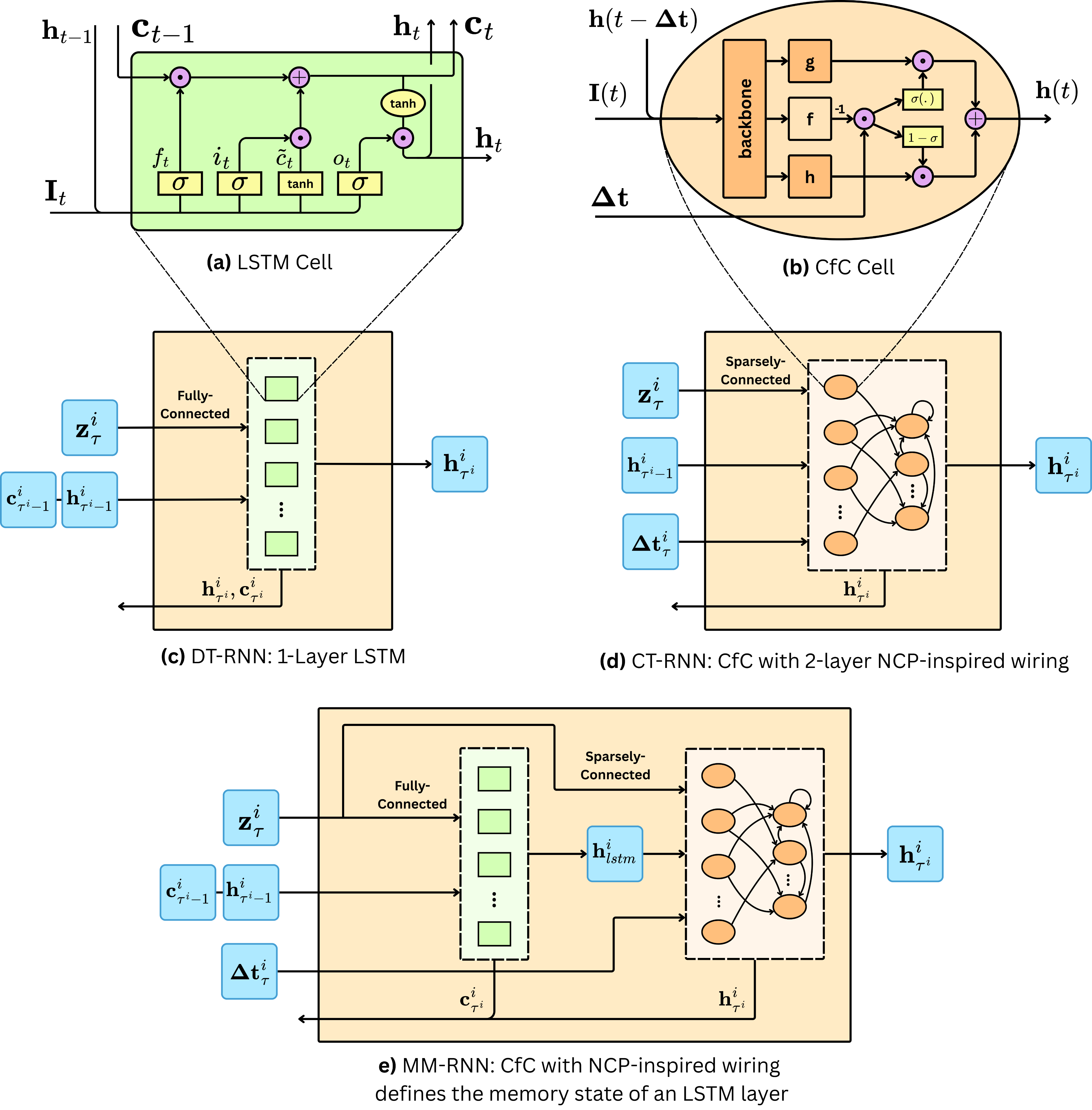}
    \caption{Architectural variants of the Recurrent Neural Network module. 
    (a) Standard LSTM cell. 
    (b) Standard CfC cell. 
    (c) \textbf{LSTM:} Processes embeddings and previous states without temporal context. 
    (d) \textbf{NCP:} The $\text{NCP}_{\text{NoMotor}}$ network models asynchronous dynamics using $\Delta t^i_\tau$. 
    (e) \textbf{MixedNCP:} An LSTM layer manages long-term dependencies and feeds its output to the $\text{NCP}_{\text{NoMotor}}$ layer to handle continuous-time execution.}
    \label{fig:rnn-variants}
\end{figure}

To investigate the optimal memory mechanism for handling asynchronous execution, we evaluate three distinct RNN architectures (Figure \ref{fig:rnn-variants}):

\begin{itemize}
    \item \textbf{Discrete-Time (LSTM):} A standard Long Short-Term Memory network. It robustly manages long-horizon information via its cell state $\mathbf{c}^i$, but processes sequences without explicit awareness of the varying continuous-time intervals $\Delta t^{i}_\tau$ between decisions:
    \begin{equation}
        ( \mathbf{h}^i_{\tau}, \mathbf{c}^i_{\tau} ) = \text{LSTM}(\mathbf{z}^i_{\tau}, \mathbf{h}^i_{\tau-1}, \mathbf{c}^i_{\tau-1}).
    \end{equation}

    \item \textbf{Continuous-Time (NCP):} A specialized adaptation of Neural Circuit Policies (NCPs). We omit the standard motor layer ($\text{NCP}_{\text{NoMotor}}$) to perform state estimation rather than direct control. Implemented with CfC cells, this architecture is structured to compute memory updates by explicitly utilizing the irregular time interval $\Delta t^i_{\tau}$:
    \begin{equation}
        \mathbf{h}^i_{\tau} = \text{NCP}_{\text{NoMotor}}(\mathbf{z}^i_{\tau}, \mathbf{h}^i_{\tau-1}, \Delta t^i_{\tau}).
    \end{equation}

    \item \textbf{Mixed-Memory (MixedNCP):} A hybrid architecture designed to investigate the integration of discrete and continuous-time components. An LSTM layer is used to manage the cell state and preserve long-term dependencies, while its output feeds into an $\text{NCP}_{\text{NoMotor}}$ layer intended to process the continuous-time execution:
    \begin{align}
        ( \mathbf{h}_{\text{lstm}}, \mathbf{c}^i_{\tau} ) &= \text{LSTM}(\mathbf{z}^i_{\tau}, \mathbf{h}^i_{\tau-1}, \mathbf{c}^i_{\tau-1}) \\
        \mathbf{h}^i_{\tau} &= \text{NCP}_{\text{NoMotor}}(\mathbf{z}^i_{\tau}, \mathbf{h}_{\text{lstm}}, \Delta t^i_{\tau}).
    \end{align}
\end{itemize}

\subsubsection{Context-Aware Belief Generator}
To act cooperatively without a centralized server, agents in a connected MANET neighborhood $\mathcal{N}^{(i)}_{t_\tau}$ elect a local coordinator. Each agent $j \in \mathcal{N}^{(i)}_{t_\tau}$ transmits its compact representation $\mathbf{x}^{j}_\tau$ to this coordinator, drastically reducing bandwidth compared to sharing raw sensor streams. 
The coordinator feeds the sequence of received state representations into a \textbf{Transformer Encoder}, which functions as a graph attention network performing message passing across the local communication topology. This yields a \textit{Context-Aware State Representation}, $\hat{\mathbf{x}}^{i}_\tau$, for each agent.
To preserve the theoretical guarantees of the multi-agent advantage decomposition theorem, decisions for the active subset of agents in the neighborhood are made sequentially. An autoregressive \textbf{Transformer Decoder} processes the context-aware states alongside the sequence of already-selected macro-actions to generate a \textit{Belief Representation}, $\hat{b}^{i}_\tau$. 

In the context of a POMDP, computing a true belief distribution over unobserved states is often intractable. However, as demonstrated in recent literature \cite{lambrechts2022recurrent}, the hidden state of an RNN trained to approximate value functions highly correlates with this true belief. Thus, $\hat{b}^{i}_\tau$ serves as a learned sufficient statistic of the shared history and preceding peer decisions required for optimal cooperative control. Depending on the chosen multi-agent coordination strategy, this module is either utilized or bypassed. In the fully integrated \textbf{Centralized Transformer (MACMAT-CT)} architecture, agents actively use this generator to share and process peer representations. In contrast, the \textbf{Independent Learner (MACMAT-IL)} variant bypasses the context-aware belief generator entirely; agents map their independent Agent State Representation ($\mathbf{x}^{i}_\tau$) directly to the action head, acting strictly on local information.

\subsubsection{Class-Specific Action Head}
Finally, $\hat{b}^{i}_\tau$ is passed to the Class-Specific Action Head, which contains separate MLPs optimized for the unique physical capabilities of each robot class (e.g., Scout vs. Rescuer). The output is a probability distribution over the macro-action space $M$, which consists of local grid waypoints and in-place rotations. 
Invalid actions---such as navigating into a wall identified in $G^{i}_\tau$---are filtered out using invalid action masking \cite{Huang_2022actionmasks} before the final macro-action $m^{i}_\tau$ is sampled and transmitted back to the executing agent.

\begin{figure*}
    \centering
    \includegraphics[width=0.75\textwidth]{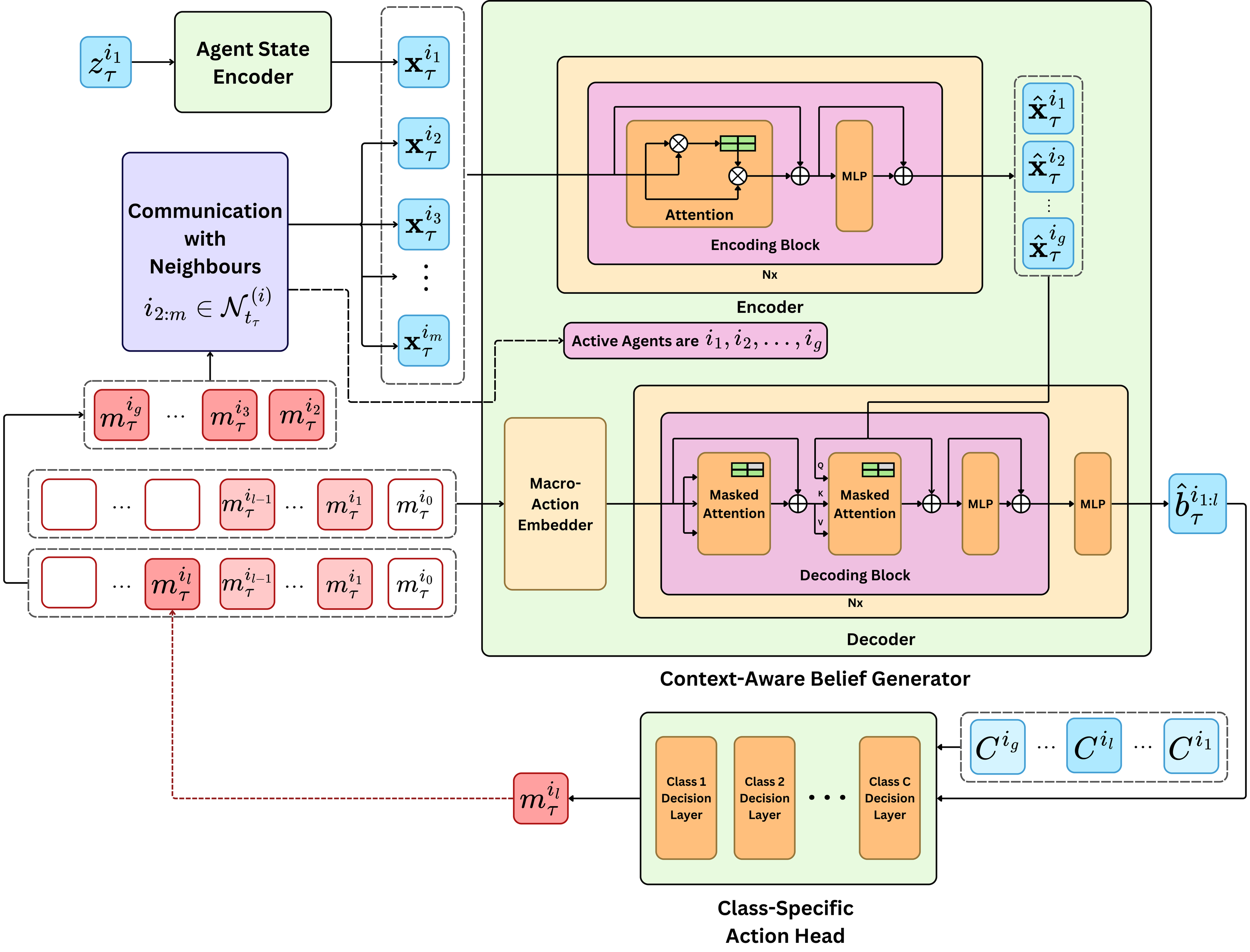}
    \caption{Information flow of the MACMAT-CT architecture onboard a coordinator robot at decision step $\tau$. The coordinator aggregates State Representations ($\mathbf{x}^{i_{1:m}}_\tau$) from communicating peers. To generate a macro-action for an active agent $i_l$, the \textit{Context-Aware Belief Generator} sequentially processes these states alongside previously selected actions ($m^{i_{1:{l-1}}}_\tau$) to output a unified Belief Representation ($\hat{b}^{i_{1:l}}_\tau$). Finally, the \textit{Class-Specific Action Head} outputs the macro-action ($m^{i_l}_\tau$) utilizing the layer corresponding to the agent's physical class. In the \textit{MACMAT-IL} variant, the Belief Generator is bypassed, mapping independent state representations directly to the action head.}
    \label{fig:MACMAT}
\end{figure*}

Figure \ref{fig:MACMAT} shows the process of the MACMAT framework on a coordinator agent at a macro-decision step $\tau$ corresponding to time step $t$.

\subsection{Asynchronous Centralized Training} \label{sec:MACMAT-training}
We investigate two distinct training paradigms to evaluate the impact of information sharing and graph attention on multi-agent coordination:
\begin{itemize}
    \item \textbf{Centralized Transformer (MACMAT-CT):} During training, all modules are deployed on a central processor. Agents form a single, global communication neighborhood, granting them access to the state representation of every other agent via the fully-connected transformer graph attention mechanism.
    \item \textbf{Independent Learner (MACMAT-IL):} Agents are trained entirely independently as decentralized learners. They rely strictly on their own local observations without integrating peer states, though they still explicitly broadcast and receive detected target coordinates via the standard communication channel.
\end{itemize}
For the fully integrated MACMAT-CT architecture, the stored transitions at the end of each training episode are aligned by macro-steps to form experience trajectories for all agents. These trajectories are used to minimize a composite loss function comprising the actor loss, critic loss, and an entropy bonus:

\begin{equation} \label{MACMAT-loss_function}
    L_{\text{Total}}(\theta,\phi) = L_{\text{Actor}}(\theta,\phi) + c_v \cdot L_{\text{Critic}}(\phi) - c_e \cdot H(\mu_\theta),
\end{equation}
where $H(\mu_\theta)$ encourages exploration by discouraging the policy from becoming prematurely deterministic, and $c_v$ and $c_e$ are the critic loss and entropy coefficients, respectively. 

The critic loss function is defined as the squared temporal difference error over the trajectories collected during the episode, given by:
\begin{equation} \label{L_critic_MACMAT}
\begin{split}
L_{\text{Critic}}(\phi) &= \frac{1}{N}\sum_{i=1}^N \frac{1}{T^i}\sum_{\tau^i=0}^{T^i-1} \Bigg[ \mathcal{R}^i_{\tau^i} \\
&\quad + \gamma V^i_{\bar{\phi}}(\hat{\mathbf{x}}^i_{\kappa^i(\tau^i+1)}) -V^i_{\phi}(\hat{\mathbf{x}}^i_{\kappa^i(\tau^i)}) \Bigg]^2,
\end{split}
\end{equation}
where $T^i$ is the total number of macro-decision steps for agent $i$, $\kappa^i$ maps the local macro-step of agent $i$ to the global macro-step, $\mathcal{R}^i_{\tau^i}$ is the accumulated primitive reward during the macro-action, and $V^i_{\bar{\phi}}$ is the local value function estimate from a slowly-updated target network with parameters $\bar{\phi}$.

The actor's loss function utilizes the Proximal Policy Optimization (PPO) clipped objective to prevent destructive, large policy updates:
\begin{equation} \label{L_actor_MACMAT}
\begin{split}
L_{\text{Actor}}(\theta,\phi) &= -\frac{1}{T}\sum_{\tau=0}^{T-1} \frac{1}{g(\tau)}\sum_{l=1}^{g(\tau)} \\ & \min\left(r_\tau^{i_l}(\theta)\hat{A}_\tau^{i_l}, \text{clip}(r_\tau^{i_l}(\theta),1\pm\epsilon)\hat{A}_\tau^{i_l}\right),
\end{split}
\end{equation}
where $g(\tau) = |\mathcal{A}_{t_\tau}|$ is the number of active agents at global macro-step $\tau$. The probability ratio $r_\tau^{i_l}(\theta)$ is defined as:
\begin{equation}
r_\tau^{i_l}(\theta)=\frac{\mu^{i_l}_\theta(m_\tau^{i_l}|\hat{\mathbf{x}}_\tau^{i_{1:l}},{\mathbf{m}}_\tau^{i_{0:l-1}})}{\mu^{i_l}_{\theta_{\text{old}}}(m_\tau^{i_l}|\hat{\mathbf{x}}_\tau^{i_{1:l}},{\mathbf{m}}_\tau^{i_{0:l-1}})}.
\end{equation} 
The advantage estimate, $\hat{A}_\tau^{i_l}$, is calculated using Generalized Advantage Estimation (GAE) \cite{schulman2018gae} based on the agent’s individual reward sequence and the local value function $V_\phi^{i_l}({\hat{\mathbf{x}}}^{i_l}_\tau)$.
The algorithm and further training details are provided in Appendix \ref{app:training_details}.

\section{Experimental Results} \label{sec:experiments}
To empirically validate the MACMAT framework, we evaluate its ability to coordinate heterogeneous teams without global maps or reliable communication. Through our experiments we compare the performance of the two MARL training paradigms and different architectural choices within the framework, as well as benchmarking the learned policies against a non-learning map-based method.

\subsection{MiniSAR Environment and Mission Setup}
\begin{figure}
    \centering
    \includegraphics[width=0.35\textwidth]{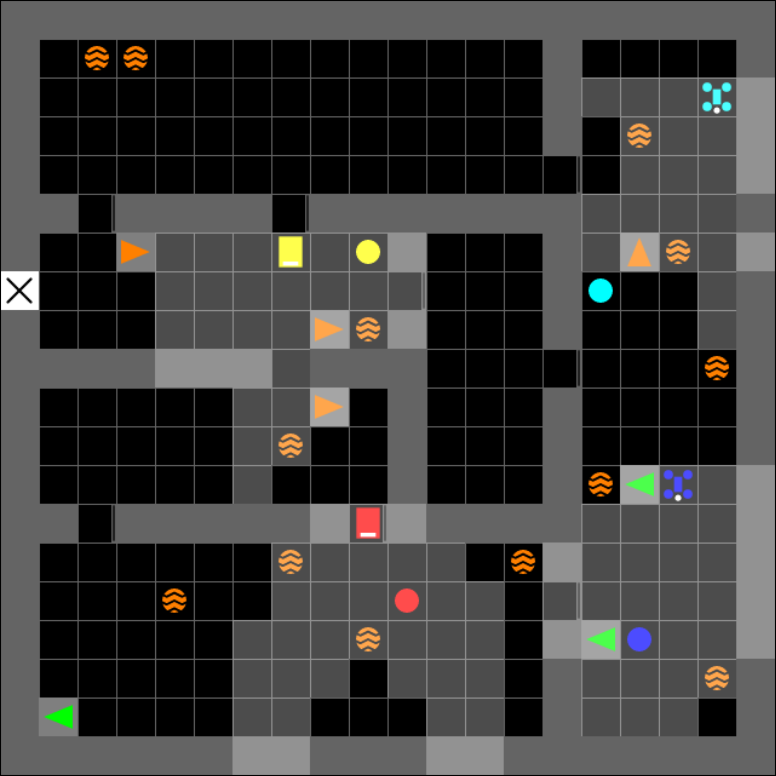}
    \caption{Two Rescuer agents (red and yellow) and two Scout agents (blue and cyan) are searching for moving targets (green). Each agent's field of view is highlighted, with their current navigation goal marked by a circle corresponding to their color. Rooms are separated by walls and doorways, and some obstacles (orange circles and triangles) are placed within them. The team's starting point is marked by X.}
    \label{fig:minigrid}
\end{figure}

All experiments are conducted in \textbf{MiniSAR}, a custom 2D grid-world simulation built upon Minigrid \cite{MinigridMiniworld23} and modified for SAR missions. 
Each environment is generated by recursively dividing the $S \times S$ space into rooms of different sizes, and randomly placing obstacles in them. Agents are placed in one of the outer rooms, and targets are randomly placed far away from them. Figure \ref{fig:minigrid} shows a snapshot of a simulated SAR mission, where two Rescuer and two Scout agents must locate and reach dynamic targets while navigating around both static and dynamic obstacles.

\subsection{Baselines and Scenarios}
All models are trained under the same training conditions, with each training episode simulating the operation of four agents in a $20 \times 20$ MiniSAR environment with static obstacles. To promote combinatorial generalization, teams are composed of either 2 Rescuers and 2 Scouts (2R2S) or 3 Rescuers and 1 Scout (3R1S), tasked with finding 2 or 3 dynamic targets. Agents receive equal global rewards for rescuing targets, supplemented by class-specific rewards to shape heterogeneous behavior. Further details regarding the environment generation and training process are provided in Appendix \ref{app:training_details}. The models we evaluate are:

\begin{itemize}
    \item \textbf{Map-Based Heuristic Baseline (\textit{Heuristic}):} A robust, classical non-learning approach relying on a shared global semantic occupancy grid. Scouts initially perform utility-driven frontier exploration \cite{julia2012comparison}, followed by a transition to a communication-relay role near known targets once the environment is fully mapped. Conversely, Rescuers utilize greedy A* search to navigate to the nearest accessible target. Rescuers without active targets revert to frontier exploration. As a final failsafe for finding any lost dynamic targets, agents sample explored free space when all frontiers are explored and no target positions are known.

    \item \textbf{Memory Architectures:} We evaluate several different memory architectures within the Agent State Encoder of the MACMAT framework. These include the discrete-time \textit{LSTM}, the sparse continuous-time \textit{NCP}, the sparse mixed-memory \textit{MixedNCP}, and a memoryless baseline, \textit{NoRNN}. To further isolate the effect of structural sparsity, we also evaluate \textit{CfC} and \textit{MixedCfC}, which replace the sparse $\text{NCP}_{\text{NoMotor}}$ wiring with fully connected, single-layer CfC cells.

    \item \textbf{Multi-Agent Coordination Strategies:} To investigate the impact of information sharing and training paradigms, we evaluate two primary coordination strategies using discrete (\textit{LSTM}) and mixed (\textit{MixedNCP}) memory models:
    \begin{itemize}
        \item \textit{Centralized Training (MACMAT-CT):} Agents are trained centrally using the full transformer encoder-decoder module, acting as a graph attention network over peer state representations. 
        \item \textit{Independent Learners (MACMAT-IL):} We bypass the graph attention mechanism. Agents are trained entirely independently, relying solely on local observations and independent state embeddings, though they still explicitly share detected target coordinates via the communication channel.
    \end{itemize}

    \item \textbf{Structural Ablation (Fully-Shared Network):} To isolate the specific contributions of our heterogeneous network design choice, we replace the class-specific action heads with an MLP with shared parameters for all agent classes. Heterogeneous behavior is instead induced by a one-hot class identifier embedded within the macro-observations of agents. Two such models are trained with \textit{LSTM} and \textit{MixedNCP} memory models within the MACMAT-CT strategy, named \textit{LSTM-NoClass} and \textit{MixedNCP-NoClass}.
\end{itemize}
Our evaluated coordination strategies serve as the direct asynchronous analogues to established MARL baselines: \textit{MACMAT-IL} acts as an Independent PPO (IPPO) baseline, while \textit{MACMAT-CT} serves as a Centralized Training with Decentralized Execution (CTDE) MAPPO baseline \cite{yu2022surprising}. We evaluate these models under five distinct conditions: \textbf{Full Comm} (global connectivity), \textbf{Moderate Loss} (signal decay $\sigma_{com}=4, d_{max}=10$), \textbf{High Loss} ($\sigma_{com}=2, d_{max}=5$), \textbf{No Comm} (agents act in total isolation), and \textbf{No Comm + No Loc.} (communication and visual-inertial localization have both failed, forcing reliance purely on local semantic grids). 
To assess the framework's zero-shot generalization, we also deployed the policies trained strictly on $20 \times 20$ maps with 4 agents and static obstacles into fundamentally different environments without any fine-tuning. These scenarios include a smaller $15 \times 15$ environment with a minimal 2-agent team (1R1S) searching for 2 targets, a significantly larger $28 \times 28$ environment populated by 6 agents (4R2S) searching for 4 targets, and the addition of dynamic obstacles to the same $20 \times 20$ environment with 4 agents.

The primary benchmark involves a team of $4$ agents---either 3 Rescuers and 1 Scout (3R1S) or 2 Rescuers and 2 Scouts (2R2S)---searching for $3$ dynamic targets in a procedurally generated $20 \times 20$ MiniSAR environment.

\subsection{Evaluation Metrics}
Each model is evaluated across $1,000$ unique MiniSAR missions, with each episode capped at a maximum horizon of $T_{max} = 1000$ time steps. We assess performance based on both mission reliability and temporal efficiency using the following metrics:
\begin{itemize}
    \item \textbf{Success Rate:} The empirical probability, calculated across all $1,000$ evaluation episodes, that the team successfully rescues every target in the environment by the maximum episode horizon $T_{max}$.
    
    \item \textbf{Penalized Mean Time to Success (PMTS):} The average episode completion time across all test runs. To mathematically unify speed and reliability into a single metric, any mission that fails to rescue all targets before the episode ends is heavily penalized by assigning it the maximum possible duration ($T_{max}$).  
    
    \item \textbf{Penalized Mean Time to Rescue (PMTR):} The global average of the time required to rescue individual targets across all episodes. Similar to PMTS, targets that are never reached are penalized with a rescue time of $T_{max}$.
\end{itemize}

\subsection{Results and Discussion} \label{sec:results}
Table \ref{tab:results_standard} details the framework's performance in the primary SAR benchmark with dynamic targets and static obstacles. Under ideal, full communication conditions, the map-based \textit{Heuristic} baseline achieves the highest efficiency ($\text{PMTS} \approx 124.64$ in 3R1S and $136.79$ in 2R2S). Because it relies on deterministic pathfinding and a perfect global occupancy grid, it excels when information flows freely. However, as communication drops, its performance degrades severely. In the High Loss condition, the \textit{Heuristic} PMTS jumps to $170.14$ (3R1S) and $205.40$ (2R2S), driven by redundant exploration and the inability to share map updates.

Conversely, the learned mapless policies demonstrate remarkable stability across all communication profiles. Comparing the memory variants reveals the advantages of structural sparsity: the dense \textit{CfC} and \textit{MixedCfC} architectures consistently underperform their sparse \textit{NCP} and \textit{MixedNCP} counterparts. This suggests that the bio-inspired, sparse wiring of the $\text{NCP}_{\text{NoMotor}}$ layers prevents the network from overfitting to the training data and specific temporal gaps. Moreover, the superiority of \textit{MixedNCP} over the purely continuous \textit{NCP} demonstrates that while continuous-time dynamics process irregular intervals effectively, the long-term gradient propagation of an LSTM layer remains essential for solving extended-horizon tasks.

The importance of explicit role specialization is highlighted by the \textit{NoClass} ablations. Models utilizing class-specific action heads (\textit{LSTM (CT)} and \textit{MixedNCP (CT)}) consistently outperformed their shared-head counterparts (\textit{LSTM-NoClass (CT)} and \textit{MixedNCP-NoClass (CT)}). This confirms that forcing a single neural pathway to optimize the distinct behavioral sub-objectives of heterogeneous agents (e.g., rapid exploration for Scouts versus target-driven navigation for Rescuers) creates conflicting gradients, whereas partitioned action heads allow shared upstream representations to be utilized effectively for specialized tasks.

Regarding partial network connectivity, a counter-intuitive trend emerges: for several mapless variants, complete communication failure (\textit{No Comm}) frequently yields better temporal efficiency than highly lossy, intermittent communication (\textit{High Loss}). This behavior suggests that intermittent connectivity injects stale or flickering state representations into the network, disrupting the learned attention weights and misleading the agents. In contrast, total isolation forces the agent to fall back entirely on its own state representation, bypassing the noisy latent representations of its peers. This noise is most pronounced in \textit{NCP (CT)}, \textit{MixedNCP (IL)}, and \textit{LSTM-NoClass (CT)}, where full communication results in less efficient navigation than partial or no communication.

Reducing the number of Rescuers from three (3R1S) to two (2R2S) increases the coordination burden. Interestingly, the independent learner strategy (\textit{LSTM (IL)}) emerged as the most temporally efficient architecture in this transition. Its PMTS dropped by only $13.5\%$ under full communication and $32\%$ under no communication, whereas the centralized transformer models (\textit{LSTM (CT)} and \textit{MixedNCP (CT)}) experienced drops of $\approx33\%$ and $48\%$, respectively. By relying strictly on decentralized training without graph attention, the \textit{MACMAT-IL} approach forces agents to learn highly self-reliant navigation policies. This strict independence allowed the network to learn a highly optimized mapping between its local semantic grid and relative target coordinates without the added complexity of interpreting data from peers. This suggests that the fully-connected transformer graph attention mechanism introduces an integration overhead; while it processes rich peer states, the added dimensionality slightly hinders the optimization of local navigation policies.

However, the true value of training with a fully-connected transformer graph attention becomes evident when agents are denied absolute coordinates (i.e., the \textit{No Comm No Localization} condition). Without VIO, the centralized transformer models (\textit{MACMAT-CT}) experience significantly less severe performance degradation compared to their independent learner counterparts. While models trained as strictly independent learners degrade into inefficient local searches when isolated, the fully integrated \textit{MACMAT-CT} models benefit from robust spatial priors internalized during centralized training. Because exposure to peer states forced the network to learn a rich mapping of spatial relationships, the individual agents retain a stronger implicit understanding of the environment's topology, allowing them to navigate and locate targets more effectively even when explicitly shared coordinates are entirely absent.

When assessing MACMAT's zero-shot generalization to dynamic obstacles (Table \ref{tab:results_dynamic_obstacles}), the \textit{LSTM (IL)} model again outperforms the \textit{LSTM (CT)} variant, except when localization and communication are both disabled. However, the \textit{CT} model using the \textit{MixedNCP} memory architecture outperforms its \textit{IL} counterpart in almost all scenarios. Dynamic obstacles make mapping expensive or impossible, often blocking pathways and forcing agents to reroute. Nonetheless, our mapless MACMAT variants maintain remarkable reliability and efficiency in the face of these dynamic changes.

Finally, evaluating zero-shot combinatorial generalization across varying environment dimensions and team compositions (Table \ref{tab:results_scalability}) highlights the scalability of the learned attention mechanism. The fully integrated \textit{LSTM (CT)} model demonstrates greater robustness to these structural shifts than the \textit{MACMAT-IL} approach. It is more efficient in the smaller $15 \times 15$ map when communication is disrupted, and remains highly competitive in the larger $28 \times 28$ map with an expanded team. Again, the \textit{MixedNCP (CT)} model outperforms the \textit{MixedNCP (IL)} under all evaluated conditions in both scenarios. Conversely, while the \textit{Heuristic} baseline achieves high efficiency in the compact $15\times 15$ environment, its performance severely degrades in larger environments when communication is highly lossy or nonexistent. This stark contrast underscores the adaptability of the MACMAT architecture for scaling to larger, more complex deployments where map-building and communication guarantees break down.

\begin{table}[htbp]
\centering
\caption{Performance in SAR Scenarios with Dynamic Targets and Static Obstacles. \textbf{Bold} indicates the overall best performance, while \underline{underline} indicates the best mapless model (if different from the overall best).}
\label{tab:results_standard}
\resizebox{\columnwidth}{!}{
\begin{tabular}{ll|ccc|ccc}
\toprule
\multirow{2}{*}{\textbf{Model}} & \multirow{2}{*}{\textbf{Condition}} & \multicolumn{3}{c|}{\textbf{3R1S}} & \multicolumn{3}{c}{\textbf{2R2S}} \\
& & \textbf{SR (\%)} & \textbf{PMTS} & \textbf{PMTR} & \textbf{SR (\%)} & \textbf{PMTS} & \textbf{PMTR} \\
\midrule
\multirow{4}{*}{Heuristic} 
& Full    & 99.5 & \textbf{124.64} & \textbf{84.36}  & 99.4 & \textbf{136.79} & \textbf{90.46} \\
& Mod.    & 99.6 & \textbf{136.64} & 90.27  & 99.6 & \textbf{152.22} & \textbf{98.30} \\
& High    & 98.3 & 170.14 & 104.92 & 96.2 & 205.40 & 122.32 \\
& None    & 99.3 & 175.85 & 111.89 & 98.7 & 208.22 & 130.58 \\
\midrule
\multirow{5}{*}{NoRNN (CT)} 
& Full    & 99.3 & 156.30 & 95.11  & 96.9 & 237.47 & 134.14 \\
& Mod.    & 99.3 & 161.51 & 97.58  & 97.0 & 245.25 & 139.14 \\
& High    & 99.3 & 165.17 & 99.57  & 97.5 & 240.59 & 137.16 \\
& None    & 99.5 & 153.72 & 94.25  & 96.8 & 244.54 & 138.24 \\
& No Loc. & 98.6 & 187.95 & 111.70 & 94.6 & 270.48 & 154.11 \\
\midrule
\multirow{5}{*}{LSTM (CT)} 
& Full    & 99.6 & 147.46 & 92.19  & 98.4 & 192.58 & 117.31 \\
& Mod.    & 99.8 & 153.08 & 95.54  & 97.8 & 218.40 & 129.60 \\
& High    & 99.3 & 150.27 & 93.56  & 97.5 & 224.33 & 129.73 \\
& None    & 99.6 & 147.64 & 93.27  & 97.8 & 215.28 & 127.88 \\
& No Loc. & 99.4 & \textbf{170.18} & \textbf{103.47} & 97.3 & \textbf{235.94} & \textbf{138.92} \\
\midrule
\multirow{5}{*}{MixedNCP (CT)} 
& Full    & 99.6 & 147.44 & \underline{91.26}  & 98.8 & 198.63 & 116.04 \\
& Mod.    & 99.6 & 153.86 & 94.69  & 98.7 & 207.65 & 123.86 \\
& High    & 99.5 & 149.98 & 92.72  & 98.4 & 217.72 & 126.59 \\
& None    & 99.3 & 151.70 & 93.93  & 98.0 & 215.25 & 126.62 \\
& No Loc. & 99.4 & 183.10 & 111.44 & 97.5 & 251.03 & 148.60 \\
\midrule
\multirow{5}{*}{LSTM (IL)} 
& Full    & 99.8 & \underline{143.00} & 92.10  & 99.5 & \underline{162.41} & \underline{103.16} \\
& Mod.    & 99.5 & \underline{142.34} & \textbf{88.77}  & 99.6 & \underline{182.62} & \underline{110.11} \\
& High    & 99.6 & \textbf{146.28} & \textbf{91.49}  & 98.4 & \textbf{197.61} & \textbf{117.34} \\
& None    & 99.7 & \textbf{143.88} & \textbf{90.28}  & 99.2 & \textbf{190.06} & \textbf{112.88} \\
& No Loc. & 99.6 & 174.66 & 106.90 & 97.9 & 256.52 & 148.25 \\
\midrule
\multirow{5}{*}{MixedNCP (IL)} 
& Full    & 99.5 & 195.42 & 121.43 & 98.7 & 253.68 & 152.24 \\
& Mod.    & 99.8 & 167.29 & 103.24 & 99.0 & 241.81 & 141.53 \\
& High    & 99.7 & 165.22 & 102.76 & 98.9 & 240.01 & 138.80 \\
& None    & 99.7 & 157.39 & 96.87  & 99.1 & 222.27 & 130.88 \\
& No Loc. & 99.5 & 207.18 & 126.51 & 97.5 & 281.06 & 166.10 \\
\midrule
\multirow{5}{*}{NCP (CT)} 
& Full    & 98.7 & 209.78 & 128.09 & 97.1 & 269.49 & 158.18 \\
& Mod.    & 99.4 & 179.07 & 109.26 & 97.1 & 262.88 & 151.73 \\
& High    & 99.8 & 178.47 & 110.09 & 98.0 & 261.51 & 152.48 \\
& None    & 99.3 & 177.25 & 107.87 & 97.7 & 252.34 & 147.90 \\
& No Loc. & 99.6 & 190.37 & 114.33 & 97.5 & 279.72 & 158.62 \\
\midrule
\multirow{5}{*}{CfC (CT)} 
& Full    & 99.0 & 230.80 & 152.11 & 96.8 & 304.72 & 191.23 \\
& Mod.    & 99.0 & 227.28 & 150.68 & 96.8 & 303.83 & 188.62 \\
& High    & 98.8 & 228.72 & 149.03 & 96.6 & 309.68 & 190.78 \\
& None    & 99.2 & 224.04 & 147.10 & 96.5 & 305.30 & 188.96 \\
& No Loc. & 99.6 & 215.32 & 141.15 & 96.5 & 296.33 & 182.13 \\
\midrule
\multirow{5}{*}{MixedCfC (CT)} 
& Full    & 99.0 & 164.42 & 99.41  & 96.2 & 247.44 & 140.00 \\
& Mod.    & 99.4 & 170.51 & 106.81 & 96.4 & 258.95 & 150.81 \\
& High    & 98.8 & 165.27 & 103.03 & 97.2 & 246.53 & 145.38 \\
& None    & 98.8 & 174.43 & 107.53 & 96.8 & 250.13 & 145.93 \\
& No Loc. & 99.1 & 210.90 & 130.87 & 96.1 & 294.53 & 173.21 \\
\midrule
\multirow{5}{*}{\begin{tabular}[c]{@{}l@{}}LSTM-NoClass \\ (CT)\end{tabular}} 
& Full    & 98.2 & 196.92 & 118.60 & 96.4 & 279.77 & 160.07 \\
& Mod.    & 99.7 & 166.27 & 103.33 & 98.3 & 236.41 & 139.53 \\
& High    & 99.1 & 168.54 & 103.44 & 98.4 & 245.61 & 140.97 \\
& None    & 99.5 & 157.38 & 97.66  & 98.0 & 227.64 & 133.56 \\
& No Loc. & 98.9 & 195.85 & 117.25 & 95.8 & 281.74 & 159.20 \\
\midrule
\multirow{5}{*}{\begin{tabular}[c]{@{}l@{}}MixedNCP-NoClass \\ (CT)\end{tabular}} 
& Full    & 99.4 & 176.59 & 109.29 & 97.5 & 240.74 & 142.01 \\
& Mod.    & 99.2 & 188.85 & 114.18 & 98.1 & 242.60 & 146.59 \\
& High    & 99.5 & 181.36 & 109.95 & 98.0 & 251.51 & 148.97 \\
& None    & 99.4 & 172.91 & 105.85 & 97.6 & 245.24 & 144.08 \\
& No Loc. & 99.1 & 227.38 & 139.31 & 96.9 & 315.37 & 190.75 \\
\bottomrule
\end{tabular}
}
\end{table}

\begin{table}[htbp]
\centering
\caption{Performance in SAR Scenarios with Dynamic Targets and Dynamic Obstacles. \textbf{Bold} indicates the overall best performance.}
\label{tab:results_dynamic_obstacles}
\resizebox{\columnwidth}{!}{
\begin{tabular}{ll|ccc|ccc}
\toprule
\multirow{2}{*}{\textbf{Model}} & \multirow{2}{*}{\textbf{Condition}} & \multicolumn{3}{c|}{\textbf{3R1S}} & \multicolumn{3}{c}{\textbf{2R2S}} \\
& & \textbf{SR (\%)} & \textbf{PMTS} & \textbf{PMTR} & \textbf{SR (\%)} & \textbf{PMTS} & \textbf{PMTR} \\
\midrule
\multirow{5}{*}{NoRNN (CT)} 
& Full    & 99.4 & 175.21 & 107.24 & 96.8 & 265.83 & 152.00 \\
& Mod.    & 99.0 & 179.94 & 107.39 & 97.8 & 259.09 & 150.16 \\
& High    & 99.4 & 177.70 & 107.43 & 96.4 & 273.80 & 155.89 \\
& None    & 99.7 & 170.92 & 104.33 & 97.3 & 267.29 & 153.63 \\
& No Loc. & 98.8 & 208.69 & 124.26 & 95.4 & 298.20 & 169.17 \\
\midrule
\multirow{5}{*}{LSTM (CT)} 
& Full    & 99.7 & 164.71 & 102.10 & 98.8 & 222.61 & 132.33 \\
& Mod.    & 99.5 & 171.70 & 105.33 & 98.4 & 237.61 & 139.97 \\
& High    & 99.9 & 161.49 & 100.86 & 98.7 & 232.28 & 138.24 \\
& None    & 99.4 & 169.71 & 104.80 & 98.3 & 238.60 & 139.91 \\
& No Loc. & 99.4 & \textbf{188.83} & \textbf{115.33} & 98.5 & \textbf{264.62} & \textbf{156.26} \\
\midrule
\multirow{5}{*}{MixedNCP (CT)} 
& Full    & 99.6 & 164.32 & 100.96 & 99.8 & 212.07 & 128.23 \\
& Mod.    & 99.0 & 172.59 & 106.10 & 98.7 & 235.19 & 139.92 \\
& High    & 99.6 & 170.18 & 104.51 & 98.4 & 239.52 & 138.17 \\
& None    & 99.3 & 173.48 & 105.97 & 98.4 & 228.84 & 133.64 \\
& No Loc. & 99.6 & 204.40 & 124.15 & 97.6 & 288.02 & 169.04 \\
\midrule
\multirow{5}{*}{LSTM (IL)} 
& Full    & 99.8  & \textbf{154.86} & \textbf{98.40}  & 99.8 & \textbf{181.95} & \textbf{113.94} \\
& Mod.    & 100.0 & \textbf{160.04} & \textbf{98.74}  & 99.1 & \textbf{210.93} & \textbf{125.41} \\
& High    & 99.6  & \textbf{157.27} & \textbf{97.74}  & 99.2 & \textbf{213.59} & \textbf{127.39} \\
& None    & 99.4  & \textbf{159.17} & \textbf{97.59}  & 99.0 & \textbf{226.88} & \textbf{132.46} \\
& No Loc. & 99.9  & 189.51          & 115.48          & 98.7 & 279.91          & 165.20 \\
\midrule
\multirow{5}{*}{MixedNCP (IL)} 
& Full    & 99.5  & 210.37 & 129.33  & 97.9 & 286.02 & 170.33 \\
& Mod.    & 99.5  & 193.51 & 116.65  & 98.4 & 268.73 & 160.17 \\
& High    & 99.4  & 193.23 & 117.24  & 98.4 & 271.71 & 157.92 \\
& None    & 99.9  & 170.86 & 105.44  & 98.6 & 260.77 & 151.80 \\
& No Loc. & 99.5  & 224.80 & 138.29  & 97.6 & 307.14 & 183.51 \\
\bottomrule
\end{tabular}
}
\end{table}

\begin{table}[htbp]
\centering
\caption{Zero-Shot Generalization (Scalability) in Static Obstacle Environments. \textbf{Bold} indicates the overall best performance, while \underline{underline} indicates the best mapless model (if different from the overall best).}
\label{tab:results_scalability}
\resizebox{\columnwidth}{!}{
\begin{tabular}{ll|ccc|ccc}
\toprule
\multirow{2}{*}{\textbf{Model}} & \multirow{2}{*}{\textbf{Condition}} & \multicolumn{3}{c|}{\textbf{1R1S (15x15 Map)}} & \multicolumn{3}{c}{\textbf{4R2S (28x28 Map)}} \\
& & \textbf{SR (\%)} & \textbf{PMTS} & \textbf{PMTR} & \textbf{SR (\%)} & \textbf{PMTS} & \textbf{PMTR} \\
\midrule
\multirow{5}{*}{Heuristic} 
& Full    & 99.7 & \textbf{89.32}  & \textbf{68.09} & 99.3 & \textbf{233.23} & \textbf{136.21} \\
& Mod.    & 99.1 & \textbf{105.51} & \textbf{77.30} & 98.7 & \textbf{273.83} & 151.45 \\
& High    & 97.9 & \textbf{125.76} & \textbf{87.99} & 96.9 & 323.10 & 174.04 \\
& None    & 99.6 & \textbf{107.72} & \textbf{79.91} & 99.4 & 357.28 & 193.97 \\
\midrule
\multirow{5}{*}{NoRNN (CT)} 
& Full    & 98.6 & 149.67 & 104.02 & 95.4 & 317.90 & 162.43 \\
& Mod.    & 99.2 & 149.15 & 105.27 & 93.0 & 359.77 & 176.94 \\
& High    & 98.7 & 158.27 & 109.78 & 91.8 & 362.51 & 177.85 \\
& None    & 97.7 & 172.28 & 117.25 & 94.8 & 322.14 & 162.17 \\
& No Loc. & 96.8 & 172.95 & 119.17 & 88.8 & 424.93 & 210.82 \\
\midrule
\multirow{5}{*}{LSTM (CT)} 
& Full    & 99.9 & 118.08 & 86.25  & 95.6 & 305.38 & \underline{155.21} \\
& Mod.    & 99.8 & 122.69 & 89.17  & 96.0 & 296.76 & 151.38 \\
& High    & 99.6 & \underline{126.58} & 92.21  & 95.3 & 295.34 & \textbf{151.20} \\
& None    & 99.6 & \underline{125.53} & 91.11  & 95.9 & 296.65 & 150.10 \\
& No Loc. & 99.3 & \textbf{144.62} & \textbf{103.06} & 96.1 & \textbf{329.26} & \textbf{168.31} \\
\midrule
\multirow{5}{*}{MixedNCP (CT)} 
& Full    & 99.4 & 123.22 & 87.73  & 95.6 & 308.44 & 156.12 \\
& Mod.    & 99.6 & 121.55 & 87.03  & 96.6 & 308.34 & 155.51 \\
& High    & 99.2 & 128.21 & \underline{91.13}  & 96.0 & 298.64 & 152.68 \\
& None    & 99.1 & 127.98 & \underline{90.54}  & 95.5 & 306.33 & 154.29 \\
& No Loc. & 99.5 & 166.88 & 119.70 & 94.3 & 366.54 & 185.56 \\
\midrule
\multirow{5}{*}{LSTM (IL)} 
& Full    & 99.7 & \underline{112.55} & \underline{82.82}  & 98.3 & \underline{291.78} & 157.56 \\
& Mod.    & 99.9 & \underline{115.14} & \underline{85.24}  & 98.3 & \underline{281.70} & \textbf{149.78} \\
& High    & 99.8 & 129.46 & 93.43  & 97.7 & \textbf{287.59} & 152.86 \\
& None    & 99.3 & 136.21 & 96.74  & 97.5 & \textbf{286.64} & \textbf{147.81} \\
& No Loc. & 98.9 & 166.12 & 117.46 & 96.1 & 343.65 & 178.97 \\
\midrule
\multirow{5}{*}{MixedNCP (IL)} 
& Full    & 99.6 & 153.11 & 112.13  & 96.6 & 377.90 & 196.70 \\
& Mod.    & 99.7 & 152.90 & 111.13  & 97.5 & 327.60 & 172.17 \\
& High    & 99.2 & 161.75 & 115.97  & 97.4 & 330.04 & 171.50 \\
& None    & 99.0 & 164.35 & 116.26  & 97.6 & 292.89 & 152.15 \\
& No Loc. & 99.3 & 179.17 & 129.97  & 95.6 & 384.74 & 201.13 \\
\bottomrule
\end{tabular}
}
\end{table}

\section{Conclusions and Future Work} \label{sec:conclusion}
We introduced MACMAT, a decentralized, mapless framework for coordinating heterogeneous multi-robot teams in dynamic, communication-denied environments. By replacing computationally expensive global maps with localized semantic processing and learned belief states, MACMAT demonstrates remarkable resilience where traditional SLAM-based heuristics fail.

Our extensive evaluations revealed a critical insight into MARL coordination strategies. While the fully integrated centralized transformer models (\textit{MACMAT-CT}) successfully utilized fully-connected graph attention to build an implicit understanding of environmental topology---allowing teams to navigate even when visual-inertial localization completely fails---they faced challenges in optimizing these attention weights under standard conditions. In contrast, the independent learner strategy (\textit{MACMAT-IL}) forced strict local self-reliance, which ultimately yielded a more temporally efficient overall policy. By discarding the complexity of interpreting peer data, the decentralized learners formed a superior, highly optimized mapping directly from their local semantic grids and relative target coordinates to macro-actions. This suggests that while centralized graph attention provides vital topological redundancy, it requires more advanced training regimes to perfectly balance peer representations with local observations without introducing noise. Furthermore, comparing memory architectures confirmed that bio-inspired structural sparsity (\textit{MixedNCP}) provides a valuable inductive bias, outperforming dense continuous networks (\textit{MixedCfC}).

Future work will focus on two primary trajectories: enhancing morphological generalization and bridging the sim-to-real gap. First, we plan to investigate replacing discrete class identifiers with continuous capability vectors to enhance combinatorial generalization \cite{mahajan2022generalization}, enabling zero-shot transfer of coordination protocols to entirely novel robot morphologies. Second, we aim to deploy the lightweight MACMAT policies (which exhibit inference times of under 10 ms) into high-fidelity 3D simulations equipped with realistic sensor noise and, ultimately, onto physical embedded hardware.

\bibliographystyle{IEEEtran}
\bibliography{IEEEabrv,refs}


\appendices
\section{Implementation Details and Training Setup} \label{app:training_details}

\subsection{Entity Dynamics and Action Spaces} \label{app:entity_dynamics}
Agents navigate using discrete actions: \textit{Forward}, \textit{Turn Left}, \textit{Turn Right}, and \textit{Stop}. To reflect heterogeneous physical capabilities, Rescuer actions require two time steps to execute, whereas Scout actions require only one. 

To simulate unpredictable environments, targets and dynamic obstacles execute a modified Brownian walk defined by the following rules:
\begin{itemize}
    \item \textbf{Intermittency \& Bias:} At any time step $t$, entities attempt to move with a probability of $P(\text{Act})=0.5$. Active movement is momentum-biased, favoring the \textit{Forward} action ($p=0.6$) over turning ($p=0.2$ each for left or right).
    \item \textbf{Obstacle Interaction:} Any forward motion impeded by boundaries or static obstacles results in a forfeited move for that time step.
    \item \textbf{Proximity Inhibition:} To simulate rescue interactions, targets freeze in place if a Rescuer is within a Manhattan distance of 2 grid cells. Dynamic obstacles do not exhibit this freezing behavior.
\end{itemize}

\subsection{Reward Formulation} \label{app:reward_structure}
To overcome the sparse rewards inherent in long-horizon MARL tasks, we employ a composite reward structure that aggregates a shared team objective with class-specific heuristic rewards. The total reward for agent $i$ at time step $t$ is:
\begin{equation*}
    R^{C(i)}(s_t,\bar{a}_t) = r_{\text{team}}(t) + r^i_{\text{individual}}(t).
\end{equation*}

\textbf{Team-Based Rewards} align the agents with the global mission milestones:
\begin{equation*}
    r_{\text{team}}(t) = r_{\text{success}}(t) + r_{\text{rescue}} + r_{\text{time}}.
\end{equation*}
Here, $r_{\text{success}}(t) = 500 \cdot (1 - 0.9\frac{t}{h})$ is a time-decaying bonus granted upon rescuing the final target. A discrete reward of $r_{\text{rescue}} = +100$ is issued globally for each target found, and a step penalty of $r_{\text{time}} = -0.1$ enforces urgency.

\textbf{Individual Rewards} promote role specialization based on the agent's class $C(i)$:
\begin{equation*}
    r^i_{\text{individual}}(t) =
    \begin{cases}
        r^i_{\text{rescue-ind}} + r^i_{\text{dist-target}}, & \text{if Rescuer}\\
        r^i_{\text{exploration}} + r^i_{\text{tracking}}, & \text{if Scout}
    \end{cases}
\end{equation*}
To mitigate the ``lazy agent'' problem, the specific Rescuer that intercepts a target receives a personal bonus of $r^i_{\text{rescue-ind}} = +100$. Rescuers also receive $r^i_{\text{dist-target}} = +0.2$ for reducing the Euclidean distance to known targets. Scouts receive a potential-based reward of $r^i_{\text{exploration}} = +0.5$ for every novel grid cell discovered, and $r^i_{\text{tracking}} = +0.2$ for keeping a target within their field of view.

\subsection{Model Complexity and Hyperparameters}
The parameter counts for the tested model variants are detailed in Table~\ref{tab:model_complexity}. For all recurrent variants, the memory state size is fixed to 128 units. For models utilizing the NCP architecture, these units are structurally partitioned into an Inter-Neuron Layer (80 units, input fanout 20) and a Command Neuron Layer (48 units, input fanout 12). The centralized training process is outlined in Algorithm~\ref{alg:macmat}, utilizing the hyperparameters listed in Table~\ref{tab:common_hyperparams}.

\begin{table}[htpb]
\centering
\caption{Comparison of trainable parameters across model architectures.}
\label{tab:model_complexity}
\footnotesize
\begin{tabular}{lcc}
\toprule
\textbf{Model} & \textbf{RNN Parameters} & \textbf{Total Parameters} \\
\midrule
NoRNN & $0$ & $762,023$ \\
LSTM (CT) & $132,096$ & $944,295$ \\
MixedNCP (CT) & $223,744$ & $1,035,943$ \\
NCP (CT) & $91,648$ & $903,847$ \\
CfC (CT) & $98,944$ & $911,143$ \\
MixedCfC (CT) & $231,040$ & $1,043,239$ \\
\midrule
LSTM (IL) & $132,096$ & $678,823$ \\
MixedNCP (IL) & $223,744$ & $770,471$ \\
\midrule
LSTM-NoClass (CT) & $132,096$ & $938,356$ \\
MixedNCP-NoClass (CT) & $223,744$ & $1,030,004$ \\
\bottomrule
\end{tabular}
\end{table}

\begin{table}[htpb]
\centering
\caption{Common hyperparameters used for training across all model variants.}
\label{tab:common_hyperparams}
\footnotesize
\begin{tabular}{lc|lc}
\toprule
\textbf{Parameter} & \textbf{Value} & \textbf{Parameter} & \textbf{Value} \\
\midrule
Embedding Size ($d$) & $128$ & Local Obs. Window ($L$) & $7$ \\
RNN Hidden Size & $128$ & Max MA Duration & $30$ \\
Trans. Att. Heads & $2$ & PPO Epochs & $5$ \\
Trans. Blocks & $1$ & PPO Clip ($\epsilon$) & $0.2$ \\
Discount Factor ($\gamma$) & $0.999$ & Value Loss Coeff. ($c_v$) & $1$ \\
GAE ($\lambda$) & $0.95$ & Init. Entropy Coeff. ($c_e$) & $0.02$ \\
Initial Learning Rate & $10^{-4}$ & Grad. Clip Norm & $2$ \\
Optimizer & AdamW & Weight Decay & $10^{-5}$ \\
\bottomrule
\end{tabular}
\end{table}

\begin{algorithm}
\footnotesize
\caption{Asynchronous Centralized Training of MACMAT}
\label{alg:macmat}
\begin{algorithmic}[1]
\Require Agents $\mathcal{I}$, episodes $K$, steps per episode $h$, minibatch size $b$
\Ensure Encoder parameters $\phi_0$, Decoder parameters $\theta_0$, Replay Buffer $B$
\For{$k=0, 1, \dots, K-1$}
    \State Initialize the environment
    \State For $i \in \mathcal{I}$: Form initial macro-observation $z^i_0$ and memory states $\mathbf{h}^i_0$, and obtain initial macro-action $m^i_0$ and value function estimate $V^i(\mathbf{x}^i_0)$ 
    \State Store $\{z^i_0, h^i_0\}_{i\in\mathcal{I}}$ in $B$
    \State Set $t \gets 0$, $\tau \gets 1$, $\tau^i \gets 1$ for all $i \in \mathcal{I}$
    \State Set all agents to busy at $t=0$, i.e., $\mathcal{A}_0 = \varnothing$
    \While{episode not done \textbf{and} $t < h$}
        \If{$\mathcal{A}_t \ne \varnothing$}
            \State Reorder agents with the permutation $\textit{perm}_\tau: \mathcal{I} \rightarrow (i_1,\dots,i_{g(\tau)},i_{g(\tau)+1}, \dots, i_N)$ (active first), with $g(\tau) = |\mathcal{A}_t|$
            \State Form macro-observation sequence $\{z^{i_l}_\tau\}_{l=1}^N$ and convert into embeddings $\{\mathbf{z}^{i_l}_\tau\}_{l=1}^N$
            \State Obtain new memory states $\{\mathbf{h}^{i_l}_\tau\}_{l=1}^N$ by inputting previous memory states $\{\mathbf{h}^{i_l}_{\tau^{i_l}-1}\}_{l=1}^N$, macro-observation embeddings $\{\mathbf{z}^{i_l}_\tau\}_{l=1}^N$, and time since last macro-decision $\{\mathbf{\Delta t}_\tau^{i_l}\}_{l=1}^N$ into the RNN module.
            \State Obtain Agent State Representations $\{{\mathbf{x}}^{i_l}_{\tau}\}_{l=1}^N$ by fusing memory and observation.
            \State Obtain Context-Aware State Representations $\{\hat{\mathbf{x}}^{i_l}_\tau\}_{l=1}^{g(\tau)}$ via the Transformer Encoder.
            \State Compute value estimates $\{V^{i_l}(\hat{\mathbf{x}}^{i_l}_\tau)\}_{l=1}^{g(\tau)}$ for active agents using the Value Head.
            \State Autoregressively generate macro-actions $\{m^{i_l}_\tau\}_{l=1}^{g(\tau)}$ for active agents based on their class.
            \State Set $\mathcal{R}^{i_l}_{\tau^{i_l}-1} \gets \mathcal{R}^{i_l}$
            \State Store $\big(\{z^{i_l}_\tau,\mathbf{h}_{\tau^{i_l}-1}\}_{l=1}^N, \{ m^{i_l}_{\tau^{i_l}-1}, \mathcal{R}^{i_l}_{\tau^{i_l}-1},$
            \Statex \hspace{2.5em} $V^{i_l}(\hat{\mathbf{x}}^{i_l}_{\tau^{i_l}-1}), \tau^{i_l}\}_{l=1}^{g(\tau)},\tau, \text{perm}_\tau\big)$ in $B$
            \State Reset $\mathcal{R}^{i_l} \gets 0$ for each $i_l \in \mathcal{A}_t$
            \State Update memory states of active agents $\{\mathbf{h}^{i_l}_{\tau^{i_l}}\}_{l=1}^{g(\tau)}$
            \State Increment counters: $\tau \gets \tau+1$, $\tau^{i_l} \gets \tau^{i_l}+1$ for all $i_l \in \mathcal{A}_t$
        \EndIf
        \State All agents execute joint primitive action $\bar{a}_t$ and receive $R^{C(i)}(s_t, \bar{a}_t)$
        \For{each $i \in \mathcal{I}$}
            \State Accumulate macro-reward: $\mathcal{R}^i \gets \mathcal{R}^i + \gamma^{t - t_{\tau^i}} R^{C(i)}(s_t, \bar{a}_t)$
        \EndFor
        \State $t \gets t+1$
    \EndWhile
    \State Align the experiences of all agents in the buffer $B$ with global macro-steps, forming $T$ experience trajectories $\big[\{z^{i_l}_\tau,\mathbf{h}_{\tau^{i_l}-1}\}_{l=1}^N,\{ m^{i_l}_{\tau^{i_l}}, \mathcal{R}^{i_l}_{\tau^{i_l}},V^{i_l}(\hat{\mathbf{x}}^{i_l}_{\tau^{i_l}})\}_{l=1}^{g(\tau)}\big]_{\tau=1}^T$
    \State Sample minibatch of $b$ experiences from $B$
    \State Update parameters: $\phi_{k+1}, \theta_{k+1} \gets$ minimize $L_{\text{Total}}(\theta,\phi)$
\EndFor
\end{algorithmic}
\end{algorithm}

\subsection{Optimization Protocol and Training Stability}
To ensure convergence and stabilize the PPO update rule, we employ several optimization techniques. The learning rate $\alpha$ follows a hybrid schedule, utilizing a linear warmup phase for the first 250 episodes to peak at $\alpha = 10^{-4}$, followed by a linear decay. The entropy coefficient $c_e$ is initialized at $0.02$ to promote early exploration and linearly decays to 0 starting from episode 1000. Gradient norm clipping (maximum L2 norm of 2) and value function clipping are also applied to prevent destabilizing parameter updates.

\begin{figure}[htpb]
    \centering
    \includegraphics[width=0.4\textwidth]{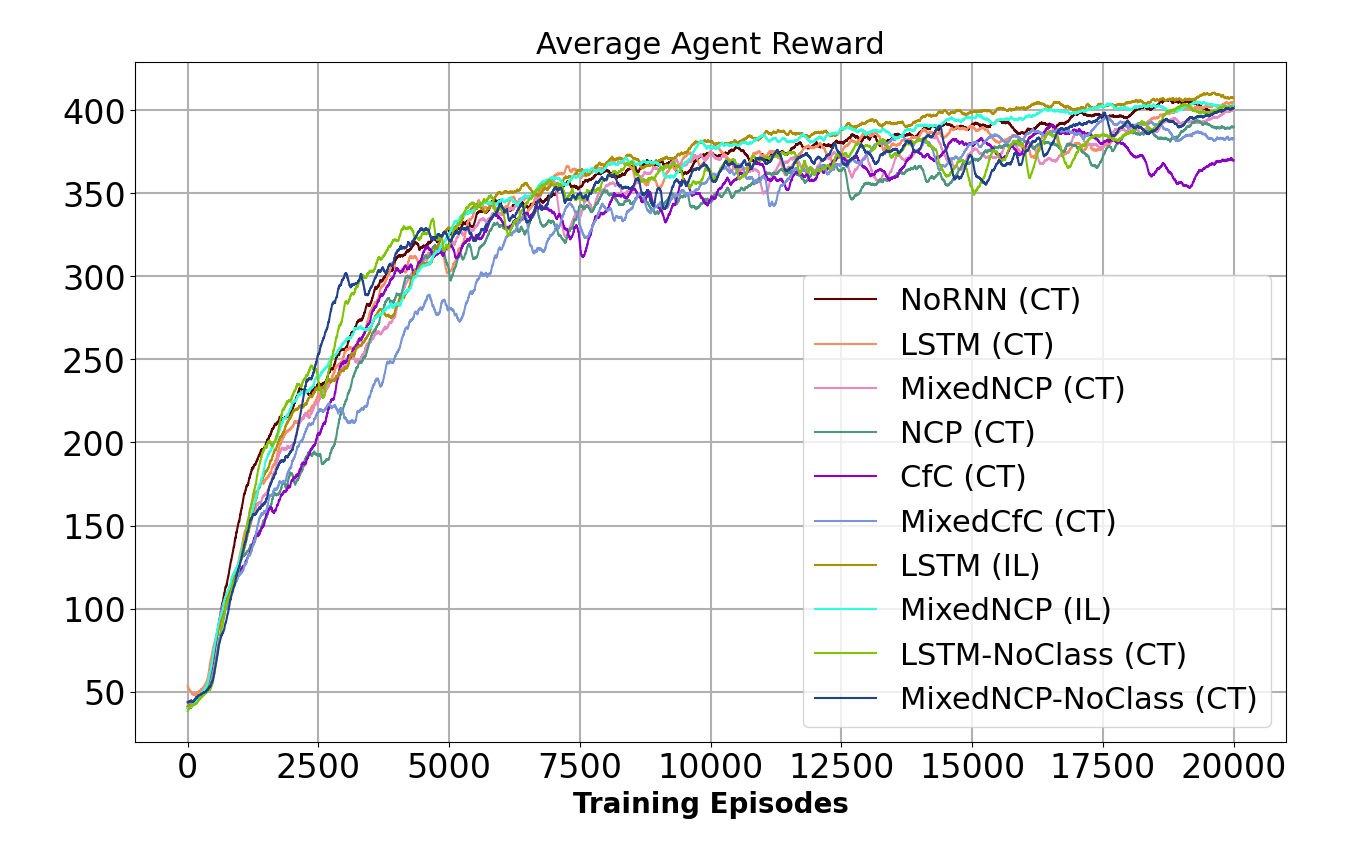}
    \caption{Progression of average agent rewards against the number of episodes during training of MACMAT variants.}
    \label{fig:training_plot}
\end{figure}

Models were trained using an AMD Ryzen 9 5950X CPU and an NVIDIA GeForce RTX 3090 GPU. The training was parallelized across 64 threads, culminating in 1.28 million total episodes (maximum horizon of 300 steps) and requiring roughly 250 hours per model. The reward curves for each trained model are shown in Figure \ref{fig:training_plot}.

\FloatBarrier

\vfill
\end{document}